\pdfoutput=1
\documentclass[11pt]{article}
\usepackage[preprint]{acl}
\usepackage{times}
\usepackage{latexsym}
\usepackage[T1]{fontenc}
\usepackage[utf8]{inputenc}
\usepackage{microtype}
\usepackage{inconsolata}
\usepackage{amsmath,amssymb,amsthm}
\usepackage{booktabs}
\usepackage{multirow}
\usepackage{tabularx}
\usepackage{colortbl}
\usepackage{graphicx}
\usepackage{xspace}
\usepackage{algorithm}
\usepackage{algpseudocode}
\usepackage{placeins}
\expandafter\def\expandafter\UrlBreaks\expandafter{\UrlBreaks\do\a\do\b\do\c\do\d\do\e\do\f\do\g\do\h\do\i\do\j\do\k\do\l\do\m\do\n\do\o\do\p\do\q\do\r\do\s\do\t\do\u\do\v\do\w\do\x\do\y\do\z\do\A\do\B\do\C\do\D\do\E\do\F\do\G\do\H\do\I\do\J\do\K\do\L\do\M\do\N\do\O\do\P\do\Q\do\R\do\S\do\T\do\U\do\V\do\W\do\X\do\Y\do\Z\do\0\do\1\do\2\do\3\do\4\do\5\do\6\do\7\do\8\do\9\do\-\do\_\do\/}

\definecolor{lsTealWash}{HTML}{EDF8F7}
\definecolor{lsGrayWash}{HTML}{F6F8FA}

\newcommand{\method}{LoopSeer\xspace}
\newcommand\blfootnote[1]{\begingroup\renewcommand\thefootnote{}\footnotetext{#1}\endgroup}
\newtheorem{theorem}{Theorem}
\newtheorem{proposition}{Proposition}
\newtheorem{lemma}{Lemma}
\newtheorem{corollary}{Corollary}

\newcommand{\nAllTwentyChainMaxOne}{10.3}
\newcommand{\nAllTwentyChainMinOne}{4.4}

\newcommand{\nBThreeHvyPnineFiveEtwoEDropOne}{2.6}

\newcommand{\nBThreeModPnineFiveEtwoEDropOne}{2.7}

\newcommand{\nBThreeSignFlipP}{0.0005}

\newcommand{\nBTwoRFivePostVsTdAbsOne}{3.4}

\newcommand{\nBTwoRThreePostVsTdAbsOne}{15.1}

\newcommand{\nBatQualMacroPp}{+0.07}
\newcommand{\nBatQualMacroPpOne}{+0.1}

\newcommand{\nBatQualTotGf}{375}

\newcommand{\nBestCtrlWSixMaxOne}{6.7}
\newcommand{\nBestCtrlWSixMinOne}{2.8}
\newcommand{\nBridgeBEightCostTok}{0.03}

\newcommand{\nBridgeBEightTokAdd}{0.79}

\newcommand{\nCrossParentFlipRFour}{178}

\newcommand{\nCrossParentTotRFour}{4,924}

\newcommand{\nDiagAllElevenPosEq}{78}
\newcommand{\nDiagAllElevenPosLess}{51}
\newcommand{\nDiagAllElevenPosMore}{248}
\newcommand{\nDiagAllElevenPosNet}{856}
\newcommand{\nDiagAllElevenPosTotal}{377}
\newcommand{\nDiagAllElevenSteps}{1,056}

\newcommand{\nDiagWidePosNet}{848}
\newcommand{\nDiagWideTertHighPct}{80}
\newcommand{\nDiagWideTertLowPct}{55}
\newcommand{\nDiagWideTertMidPct}{68}
\newcommand{\nDomainFortyEightMinOne}{4.5}

\newcommand{\nExpBWThreeGlUlMax}{15.7}

\newcommand{\nExpBWThreeGlUlMin}{14.3}

\newcommand{\nFpEightEmitted}{2,547}

\newcommand{\nIncoInkSpd}{2.96}

\newcommand{\nInkMtpGain}{6.1}
\newcommand{\nInkMtpSpd}{2.16}

\newcommand{\nLiveGpBEightOptCiHi}{3.12}
\newcommand{\nLiveGpBEightOptCiLo}{0.06}

\newcommand{\nLiveGpBEightOptPctTwo}{1.45}
\newcommand{\nLiveGpBEightWSixCommitPctOne}{4.7}

\newcommand{\nLiveGpBFourOptCiHi}{8.59}
\newcommand{\nLiveGpBFourOptCiLo}{3.77}

\newcommand{\nLiveGpBFourOptPctTwo}{6.10}
\newcommand{\nLiveGpBFourWSixCommitPctOne}{7.5}

\newcommand{\nLiveGpSelExtraMaxMs}{0.22}
\newcommand{\nLiveGpSelExtraMinMs}{0.16}

\newcommand{\nLooChainWidthMaxAbsCeil}{0.53}
\newcommand{\nLooChainWidthMaxPct}{+0.52}
\newcommand{\nLooChainWidthMinPct}{$-$0.30}

\newcommand{\nPeakLooBEight}{+1.64}
\newcommand{\nPeakLooBFour}{+3.16}

\newcommand{\nPstarBEightDeltaFp}{145}
\newcommand{\nPstarBEightDeltaPc}{28}

\newcommand{\nPstarBEightNeedSteps}{140}
\newcommand{\nPstarBEightPdiffSteps}{88}

\newcommand{\nPstarBEightWFiveNeedSteps}{133}
\newcommand{\nPstarBEightWFourNeedSteps}{83}
\newcommand{\nPstarBEightWThreeNeedSteps}{25}
\newcommand{\nPstarKSixteenDriftPp}{0.03}
\newcommand{\nPstarTmlFpMaxOne}{4.1}

\newcommand{\nPstarTmlFpMinOne}{2.7}

\newcommand{\nPstarTmlRetScMaxOne}{92.9}
\newcommand{\nPstarTmlRetScMinOne}{90.7}
\newcommand{\nPstarTotalPairs}{4,608}

\newcommand{\nQualMatchInkSpd}{2.98}
\newcommand{\nQualMatchMaxGain}{8.3}
\newcommand{\nQualMatchMinGain}{4.9}

\newcommand{\nRTwoDfAlnInt}{454}

\newcommand{\nRTwoDfRawInt}{155}

\newcommand{\nReviewIncoNative}{4.4}

\newcommand{\nSFourteenBEightWideCommitPct}{9.9}

\newcommand{\nSFourteenBEightWideTimePct}{12.8}
\newcommand{\nSFourteenChainWidthLossPct}{0.08}
\newcommand{\nSFourteenDcalChainScOneGainTwo}{4.48}
\newcommand{\nSFourteenDcalChainScOneHi}{+6.34}
\newcommand{\nSFourteenDcalChainScOneLo}{+2.72}
\newcommand{\nSFourteenSixCtrlBEightHi}{+4.32}
\newcommand{\nSFourteenSixCtrlBEightLo}{+0.73}
\newcommand{\nSFourteenSixCtrlBEightTwo}{+2.79}
\newcommand{\nSFourteenSixCtrlBFourHi}{+7.45}
\newcommand{\nSFourteenSixCtrlBFourLo}{+3.37}
\newcommand{\nSFourteenSixCtrlBFourTwo}{+6.41}
\newcommand{\nSFourteenSixCtrlBSixteenHi}{+4.00}
\newcommand{\nSFourteenSixCtrlBSixteenLo}{+1.21}
\newcommand{\nSFourteenSixCtrlBSixteenTwo}{+3.52}
\newcommand{\nSFourteenSixCtrlBThirtyTwoHi}{+4.44}
\newcommand{\nSFourteenSixCtrlBThirtyTwoLo}{+2.57}
\newcommand{\nSFourteenSixCtrlBThirtyTwoTwo}{+3.64}

\newcommand{\nSOneCMarlinDeltaShare}{82.0}

\newcommand{\nSOneCVerSpreadMaxTwo}{1.22}
\newcommand{\nSSixAOneGfGc}{4.8}

\newcommand{\nSSixASixGfGc}{4.7}

\newcommand{\nSThirteenBEightTightGlUlOne}{15.3}

\newcommand{\nSThirteenBEightWideGfGlOne}{3.0}

\newcommand{\nSThirteenDcalInkEce}{0.080}

\newcommand{\nSThirteenFpInkDropX}{7,793}

\newcommand{\nSThirteenFpInkFlipToks}{5}
\newcommand{\nSThirteenFpInkFlips}{10}

\newcommand{\nSThirteenMtpBEightScOneGfGlOne}{3.1}
\newcommand{\nSThirteenMtpBEightWideGfGlOne}{5.4}
\newcommand{\nSThirteenMtpBSixteenScOneGfGlOne}{1.9}
\newcommand{\nSThirteenMtpBSixteenWideGfGlOne}{4.5}

\newcommand{\nSThirteenScOneSrMaxOne}{9.2}
\newcommand{\nSThirteenScOneSrMinOne}{4.9}

\newcommand{\nSconvFpCtrlNodes}{140}
\newcommand{\nSconvLinCtrlNodes}{294}
\newcommand{\nSconvPoolAncMatch}{1,125}
\newcommand{\nSconvPoolFlatMatch}{1,028}
\newcommand{\nSconvRatioMax}{6.5}

\newcommand{\nSconvTotalNodes}{1,142}

\newcommand{\nXpTTwoFourLatMax}{3.6}

\title{\method: Budgeted Forest Speculative Decoding for\\Looped MoE Language Models}

\author{Muhan Xiao$^{1}$ \quad Bo Zhou$^{2}$ \quad Shijian Li$^{2}$\thanks{Corresponding author.} \\
  $^{1}$College of Artificial Intelligence, Zhejiang University, Hangzhou, China \\
  $^{2}$College of Computer Science and Technology, Zhejiang University, Hangzhou, China \\
  \texttt{\{humor, zbo, shijianli\}@zju.edu.cn}}

\begin{document}
\maketitle
\blfootnote{Code: \url{https://github.com/Susuguro/LoopSeer}.}

\begin{abstract}
Looped Mixture-of-Experts (MoE) models repeatedly load a sparse core to generate each token.
At a fixed batch size and verification budget, chains and trees activate similar numbers of experts and take nearly the same time to verify.
If requests can already share slots unevenly, when must the best allocation branch?
For strictly decreasing path scores, a test on greedy chains decides when no choice of one path per request can match the best forest's draft score.
For fixed candidates, this absolute score advantage never shrinks as the budget grows.
Our training-free decoder \method{} aligns drafter readouts across loop depths, scores paths globally, and verifies a shared forest in synchronized passes with branch-isolated causal convolutions.
Across twenty-three greedy single-request settings, \method{} beats aligned chains by \nAllTwentyChainMinOne{}\%--\nAllTwentyChainMaxOne{}\%, reaching \nIncoInkSpd{}$\times$ autoregressive throughput on Inkling 2 Mini.
On held-out four-pass TML-varloop batches with a parallel drafter, it beats the fastest control at six slots per request by \nBestCtrlWSixMinOne{}\%--\nBestCtrlWSixMaxOne{}\%, leads smaller batches at each policy's fastest width, and nearly ties reallocated chains on larger ones.
\end{abstract}

\section{Introduction}
\label{sec:intro}

\begin{figure}[t]
  \centering
  \includegraphics[width=\columnwidth]{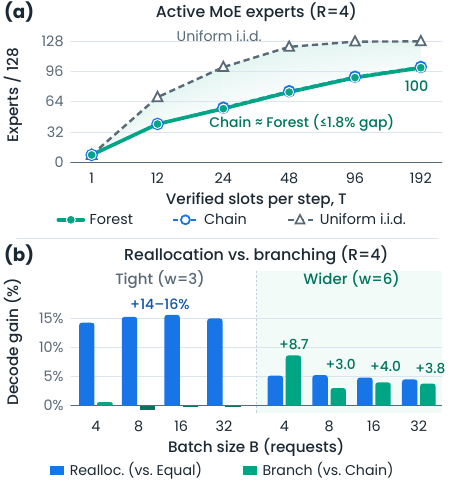}
  \caption{\textbf{Chains and forests activate similar expert counts, while wider budgets unlock branching.} (a) Frozen-prefix active experts vs.\ uniform routing. (b) Held-out four-pass TML-varloop reallocation and branching gains (Table~\ref{tab:batch}, Appendix Table~\ref{tab:bridge}). Optimal widths appear in Figure~\ref{fig:width_law}.}
  \label{fig:teaser_law}
\end{figure}

Looped language models scale compute per token by repeating a shared layer block \citep{dehghani2019universal,geiping2025huginn}.
Looped Mixture-of-Experts (MoE) models keep each pass sparse via top-$k$ routing \citep{lee2026sparse,wang2026smelt}, while autoregressive (AR) decoding still reloads expert weights on every pass on Inkling 2 Mini and TML-varloop \citep{tml2026inkling}.

Speculative decoding amortizes weight reads by verifying multiple candidate tokens in one target call \citep{leviathan2023fast,chen2023accelerating}.
Because sparse routing concentrates on popular experts, verifying a fixed position budget activates far fewer unique experts than uniform routing (Figure~\ref{fig:teaser_law}a), and chains and forests take nearly the same time to verify.
Once requests can share those verification positions unevenly, what does branching still buy?

Consider eight requests on four-pass TML-varloop.
With 24 slots, an equal split gives each request a root and two draft tokens.
Letting predictable requests grow longer chains raises throughput by \nSThirteenBEightTightGlUlOne{}\% over this split (Figure~\ref{fig:teaser_law}b).
Reallocation accounts for the gain at that budget.
With 48 slots, chains reach less likely continuations, and branching adds \nSThirteenBEightWideGfGlOne{}\% over reallocated chains.
Even so, the forest runs fastest at 32 slots.

To see when a branch earns a slot, ask which continuation it would replace.
A request with room to grow can take the weakest removable slot in the batch.
A request at its limit must give up one of its own.
We show that these two replacement costs determine when maximizing draft score requires a branch, even if each request is free to change its path and length.
The distinction matters because a path that starts with a second choice can have a stronger continuation.
We compare against the best set of single paths in the same candidate trees.
A dynamic program finds the best path at each length, then assigns lengths jointly across requests.
This separates the value of branching from that of finding a better path.

\begin{figure*}[t]
  \centering
  \includegraphics[width=\textwidth]{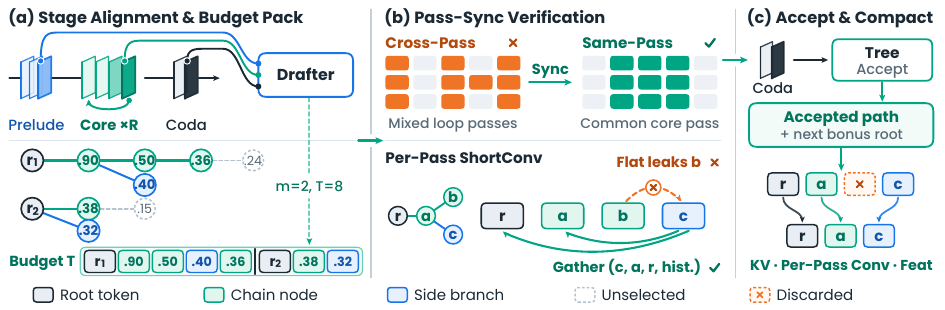}
  \caption{\textbf{\method{} verifies stage-aligned trees pass-synchronously with isolated branch states.} (a) Two requests share a fixed budget using aligned features ($m{=}2$). (b) Candidates advance through synchronized core passes while ShortConv gathers each branch's own ancestors and skips siblings. (c) Only the accepted path extends the committed prefix, discarding rejected branches.}
  \label{fig:arch}
\end{figure*}

Our decoder, \method{}, builds that shared forest directly without training (Figure~\ref{fig:arch}).
When loop depth changes, fixed readouts shift passes or clip outside the network, so we anchor each readout to its physical layer and select scoring rules on development prompts.
The verifier then packs the selected trees into one synchronized call.
Because adjacent tokens in memory may be siblings, each causal convolution (ShortConv) gathers only the history on its own path.

We make three contributions:
\begin{itemize}
\item \textbf{When branching is necessary.} For strictly decreasing path scores, comparing alternatives with removable tails tells us when every draft-score optimum must branch. With fixed candidates, this absolute score gap to optimal single paths never shrinks as budget grows.
\item \textbf{A shared forest for Looped MoEs.} We introduce \method{}, a training-free decoder combining stage-locked readouts, calibrated global slot allocation, and pass-synchronized verification with branch-isolated ShortConv.
\item \textbf{Decoding gains.} With a parallel drafter on four-pass TML-varloop, \method{} beats the fastest wide control by \nBestCtrlWSixMinOne{}\%--\nBestCtrlWSixMaxOne{}\%. On small batches, it outpaces optimal single paths and leads at peak width. Across 23 single-request settings, trees beat aligned chains by \nAllTwentyChainMinOne{}\%--\nAllTwentyChainMaxOne{}\%, reaching \nIncoInkSpd{}$\times$ AR on Inkling 2 Mini.
\end{itemize}

\section{Related Work}
\label{sec:related}

\paragraph{Looped Language Models.}
Universal Transformers recur within the encoder and decoder, Ouro repeats its layer stack \citep{dehghani2019universal,zhu2025ouro}, and Huginn loops a shared core between prelude and coda blocks \citep{geiping2025huginn}.
Dory separately tests last-loop KV caching and one-to-four-pass self-speculation \citep{fishman2026dory}.
In a repeated MoE core, routing changes across passes \citep{lee2026sparse,wang2026smelt}, and TML-varloop also lets the decoder vary loop depth \citep{tml2026inkling}.

\paragraph{Speculative Decoding.}
Tree attention lets a target verify alternative continuations together \citep{miao2024specinfer,li2024eagle,li2024eagle2}, and SpecExec caches target distributions along a draft tree for direct sampling \citep{svirschevski2024specexec}.
Tree search can account for hardware cost and expansion payoff \citep{chen2024sequoia,wang2025opttree,wang2026smart}.
Parallel drafters predict token blocks in one pass, score parent-conditioned children, or adapt trees to load \citep{chen2026dflash,li2026pctree,zhou2026treespark,huang2026multifuture}.
In batches, TETRIS reallocates slots across chains while D-cut prunes depth as batches grow \citep{wu2025tetris,liu2026dcut}.
CAST ranks paths globally, AdaServe reserves slots for latency targets, and D3Tree learns which nodes to retain \citep{lee2026cast,li2025adaserve,nie2026d3tree}.
On MoEs, Cascade and EVICT resize budgets while EcoSpec favors expert reuse \citep{saxena2025cascade,pan2026evict,xie2026ecospec}.
ECHO gives a sufficient condition for a transfer between requests to improve expected acceptance \citep{hu2026echo}.

A global ranking constructs one optimal forest.
Even if it forks, a different allocation might attain the same score with one path per request.
We characterize when every optimum must branch and ask whether the largest gain from branching coincides with peak throughput.

\paragraph{Looped LM Decoding.}
LoopSpec and WaveFront draft on early passes while verifying earlier tokens on deeper passes \citep{cho2026loopspec,ha2026wavefront}, and DAS lets shallow queries read full-depth prefix values \citep{li2026das}.
LoopAhead predicts multiple tokens from early states \citep{liu2026loopahead}, Floodgates fills masked blocks via shallow adapters \citep{suleymanzade2026floodgates}, and CopyLoop screens copied spans at a shallow pass \citep{du2026copyloop}.
LoopSkim \citep{xiao2026loopskim} admits shallow prefixes and corrects deeper mismatches asynchronously on dense models.
On TML-varloop, 2DSD pipelines single-request early drafting with intermediate readouts, final-pass features, and ancestor ShortConv \citep{kim2026twodsd}.
\method{} synchronizes passes and extends ancestor ShortConv to ragged batched trees.

\section{Method}
\label{sec:method}

\method{} aligns drafter readouts across loop depths and verifies shared forests through a repeated sparse-MoE core between a prelude and a coda (Figure~\ref{fig:arch}).

\subsection{What Does a Verification Slot Cost?}
\label{sec:rethinking}

A request starts with its last target token as the pending root.
The verifier predicts the next token and follows matching children until a mismatch or a stop.
Across $B$ requests, a budget of $T$ positions covers $B$ roots and $T{-}B$ draft proposals, with average width $w{=}T/B$.

Over steady-state runs committing $A(S)$ tokens per step from forest $S$, throughput satisfies
\begin{equation}
  \rho(S) = \frac{\mathbb{E}[A(S)]}{\mathbb{E}\big[t_{\text{ver}}(S) + t_{\text{draft}}(S) + t_{\text{com}}(S)\big]},
  \label{eq:throughput_law}
\end{equation}
where the denominator sums verification, drafting, and commit time.
At a fixed batch size and budget, chains and trees route tokens to similar numbers of experts (Figure~\ref{fig:teaser_law}a).
On four-pass TML-varloop, the time to verify a batch varies by at most \nSOneCVerSpreadMaxTwo{}\% across policies (Appendix Table~\ref{tab:app_breakdown}a).
We can thus study allocation before choosing the budget.

\subsection{Aligning Readouts and Scoring Paths}
\label{sec:method_align}

\paragraph{Keeping the same layer.}
Suppose a drafter reads the last layer of the final core pass.
Adding a pass moves that fixed index into the penultimate pass.
Simply rescaling all indices can also change the physical layer, since only the core repeats.
\method{} keeps the stage and layer offset fixed.
Prelude readouts stay in place, while final-pass and coda readouts move with the end of the core.
For interior passes, we map the relative midpoint of the original pass to the new depth.
This unifies final-pass and midpoint mapping \citep{kim2026twodsd,quorafind2026inklingmlx} across drafters, including built-in multi-token prediction (MTP) heads (Appendix~\ref{app:taps}).

\paragraph{Scoring a path.}
A candidate contributes another token if the target matches the path to it and can continue.
We estimate its reach probability by multiplying draft probabilities $q(e)$ along the path $P(v)$, giving the root unit score.
For one prefix-closed tree $S_b$ per request, the total draft score is
\begin{equation}
  F(S) = \sum_{b=1}^{B} \sum_{v \in S_b} \hat{s}(v), \enspace
  \hat{s}(v) = \prod_{e \in P(v)} q(e).
  \label{eq:path_score}
\end{equation}
Summing true reach probabilities gives the expected token count even for dependent matches.
We keep edge probabilities from before pruning.
Renormalizing over retained children would give every step of a chain probability one.

\paragraph{Comparing branches across depths.}
A second choice near the root can outrank a deeper continuation that needs several consecutive matches.
DFlash-2 scores children conditioned on their parent over sixteen candidates per offset \citep{inco2026dflash2,kim2026twodsd}.
MTP normalizes over the full vocabulary.
Temperature scaling, with or without the checkpoint softcap, preserves sibling order but can change which path wins across depths.
We select one rule per target--drafter pair on development prompts before held-out tests (Appendix~\ref{app:scoring}).

\subsection{When Does a Branch Earn a Slot?}
\label{sec:method_forest}

\begin{figure}[t]
  \centering
  \includegraphics[width=\columnwidth]{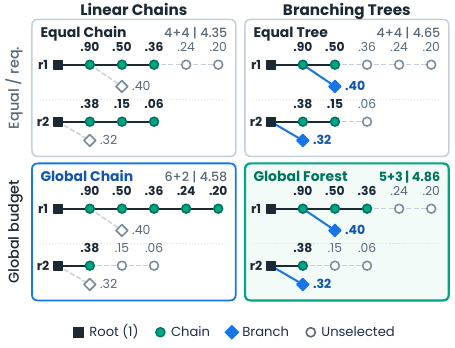}
  \caption{\textbf{Two single-slot exchanges raise total draft score.} Two requests share 8 positions ($m{=}2$). Equal splits evenly, Global reallocates across requests, and Forest swaps weaker tails for branches.}
  \label{fig:policy_2x2}
\end{figure}

Figure~\ref{fig:policy_2x2} separates two decisions.
Rows change how requests share slots, and columns change whether they can branch.
Global Chain reallocates slots across primary paths, which follow the top child at every step.
Global Forest uses the same ranking but admits alternatives.

Two exchanges explain the bottom row.
First, request 1 replaces its weakest continuation with a second choice near the root, doubling the score of that slot from 0.20 to 0.40.
Next, request 2 offers a branch worth 0.32 for the remaining tail worth 0.24 on request 1.
Only this second exchange moves a slot between requests.
Neither exchange adds a position to the verifier's input.

\paragraph{Building the forest.}
We give each request a floor $m$ of one or two slots and a cap $W_{\max}$.
Among prefix-closed trees we solve
\begin{equation}
\begin{aligned}
  \max_{\{S_b\}} \;& F(S) \\
  \text{s.t.} \;& \textstyle\sum_{b=1}^{B} |S_b|{=}T,\; m \le |S_b| \le W_{\max}\;\forall b.
\end{aligned}
\label{eq:forest_obj}
\end{equation}
We reserve each root and, for a two-slot floor, its top child, then fill free slots by descending path score while skipping full requests.
Since a child never outscores its parent, breaking ties by ascending depth then a fixed request--node order keeps all ancestors and yields a global optimum (Appendix Lemma~\ref{lem:topk_forest}).
DFlash-2 merges local lists and MTP expands parents in waves, both matching serial selection under the same scores and tie order (Appendix Algorithm~\ref{alg:loopseer}).

\paragraph{Which tail can a branch replace?}
Fix prefixes, finite candidate trees, unrenormalized conditional edge probabilities in $[0,1]$, and the tie order.
Global Chain follows each parent's top child under this order.
Assume each primary chain can reach the cap, with $Bm < T \le B W_{\max}$ and $m{\in}\{1,2\}$.
A Global Chain tail is removable if its request exceeds the floor.
For request $b$, let $\beta_b$ be the best path score of a non-primary child along its selected chain, or zero if none exists.
Its threshold $\theta_b$ is its own tail score if request $b$ is full, and the lowest removable tail score in the batch otherwise.

\begin{proposition}[One-slot exchange]
\label{prop:branch_criterion}
\normalfont
Under these assumptions, branching beats reallocated primary chains exactly when one replacement pays off,
\begin{equation}
  F^*_{\rm forest} - F^*_{\rm chain} > 0
  \;\Longleftrightarrow\;
  \max_{b}(\beta_b - \theta_b) > 0,
  \label{eq:exchange}
\end{equation}
with gain $\beta_b-\theta_b$ for one swap from Global Chain.
\end{proposition}

Every detour starts with a skipped sibling whose score bounds all its descendants.
Because a second choice carries at most half the probability mass, branching cannot help when all removable tails score at least one half.

\paragraph{When every optimum branches.}
Let $P^*$ be the best score when each request chooses any path and length under the same bounds.
For edge probabilities in $(0,1)$, the exchange test fires exactly when $F^*_{\rm forest} > P^*$ and every optimal forest must branch.
Suppose single paths attain $F^*_{\rm forest}$.
At a path's first deviation from the primary chain, the skipped first choice scores at least as much as the chosen child and strictly more than that child's descendants.
Swapping the last node for the skipped choice improves the score unless the path ends in a tie at that fork.
Undoing all such ties yields equally good primary chains, so the test cannot fire (Proposition~\ref{prop:branch_criterion}).
In Figure~\ref{fig:policy_2x2}, the best displayed path pair scores 4.58 against 4.86 for the forest.

\begin{figure*}[t]
  \centering
  \includegraphics[width=\textwidth]{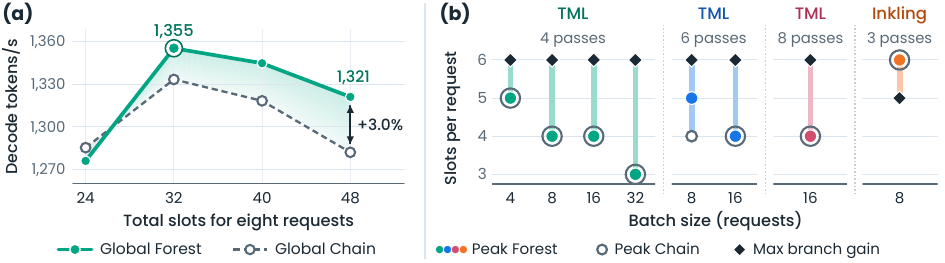}
  \caption{\textbf{The largest branching gain and the fastest forest occur at different budgets.} (a) For eight requests on four-pass TML-varloop (2DSD DFlash-2), Global Forest peaks at 32 slots and gains most over Global Chain at 48. (b) Across eight DFlash-2 sweeps, filled circles and rings mark the fastest tested widths of Forest and Chain (matching in 7/8 sweeps). Diamonds mark the largest relative gain over same-width Global Chain.}
  \label{fig:width_law}
\end{figure*}

\begin{proposition}[Widening the budget]
\label{prop:gap_monotone}
\normalfont
Under Proposition~\ref{prop:branch_criterion}'s assumptions, for fixed candidates at adjacent feasible budgets, the absolute draft-score gap satisfies
\begin{equation}
  \Delta(T) = F^*_{\rm forest}(T) - F^*_{\rm chain}(T) \ge \Delta(T-1).
  \label{eq:gap_monotone}
\end{equation}
\end{proposition}
The forest matches or beats the primary chain at every rank per request and after pooling.
A tail-removal argument gives the same monotonicity for $F^*_{\rm forest}(T)-P^*(T)$ (Appendix~\ref{app:proof_branch}), while longer steps can make throughput peak earlier (Figure~\ref{fig:width_law}).

\subsection{Pass-Synchronized Path Verification}
\label{sec:method_verify}

\method{} packs trees of different sizes into one tensor.
The nodes advance through the core together, so each MoE layer processes the forest in one call per pass.
Mixing passes across requests raises MoE latency by up to \nXpTTwoFourLatMax{}\% in an Inkling 2 Mini microbenchmark (Appendix Table~\ref{tab:app_crosspass}a).

The packed order can put siblings side by side.
In Figure~\ref{fig:arch}b, \texttt{b} precedes \texttt{c} in memory, but both are children of \texttt{a}.
Each node takes its position from the committed prefix length plus its depth.
Its attention mask exposes only that prefix, its ancestors, and itself.
For ShortConv we extend ancestor gathering \citep{huang2026multifuture,kim2026twodsd} to ragged batches.
At \texttt{c}, the width-four filter reads \texttt{c}, \texttt{a}, the root, and one cached prefix state for the current pass.

After the coda, we follow greedy predictions or direct target draws \citep{svirschevski2024specexec}.
If the target picks \texttt{a} then \texttt{c} and leaves the tree, we retain the root, \texttt{a}, and \texttt{c} in each pass's attention and convolution caches (Figure~\ref{fig:arch}c).
We update the draft features and, if generation continues, make the next token the pending root.
This preserves the sequential history (Appendix~\ref{app:proof_tvd}).

\begin{theorem}[Causal Equivalence under Exact Arithmetic]
\label{thm:tvd0}
\normalfont
Assume exact arithmetic, token-wise normalization, deterministic token-wise routing without capacity drops, and isolated request states.
For prefix-closed proposals independent of future target draws given the history, the verifier above preserves exact sequential target conditionals (total variation distance $\mathrm{TVD}{=}0$) through stopping under greedy decoding and direct target sampling.
\end{theorem}

\section{Experiments}
\label{sec:experiments}

\subsection{Evaluation Setup}
\label{sec:exp_setup}

\begin{table*}[t]
\centering
{\footnotesize
\renewcommand{\arraystretch}{0.98}
\setlength{\tabcolsep}{3.67pt}
\begin{tabular}{ccrrrr>{\columncolor{lsTealWash}}r>{\columncolor{lsTealWash}}r>{\columncolor{lsTealWash}}r}
\toprule
 & & \multicolumn{5}{c}{Decode throughput (tok/s)} & \multicolumn{2}{c}{Forest vs.\ fastest control (\%)} \\
\cmidrule(lr){3-7} \cmidrule(lr){8-9}
$B$ & $w$ & AR & Equal Chain & Equal Tree & Global Chain & \multicolumn{1}{r}{Global Forest} & \multicolumn{1}{r}{Same width [95\% CI]} & \multicolumn{1}{r}{Peak vs.\ peak [95\% CI]} \\
\midrule
\multirow{2}{*}{4} & 3 & \multirow{2}{*}{407.3} & 671.7 & 671.4 & 768.0 & \textbf{772.6} & \textbf{+0.60} [+0.19, +1.03] &  \\
 & 6 &  & 762.4 & 816.3 & 801.9 & \textbf{871.4} & \textbf{+6.74} [+4.01, +9.82] & \multirow{-2}{*}{\textbf{+3.66} [+1.55, +5.98]} \\
\midrule
\multirow{2}{*}{8} & 3 & \multirow{2}{*}{769.5} & 1,114.5 & 1,121.5 & \textbf{1,285.4} & 1,276.1 & $-$0.72 [$-$1.74, +0.18] &  \\
 & 6 &  & 1,218.0 & 1,285.1 & 1,282.1 & \textbf{1,321.0} & \textbf{+2.79} [+0.73, +4.32] & \multirow{-2}{*}{\textbf{+1.64} [+0.37, +2.89]} \\
\midrule
\multirow{2}{*}{16} & 3 & \multirow{2}{*}{1,312.9} & 1,760.1 & 1,778.6 & \textbf{2,036.2} & 2,032.4 & $-$0.19 [$-$0.43, +0.13] &  \\
 & 6 &  & 1,820.3 & 1,909.4 & 1,908.3 & \textbf{1,984.8} & \textbf{+3.95} [+1.21, +5.23] & \multirow{-2}{*}{+0.15 [$-$1.25, +1.74]} \\
\midrule
\multirow{2}{*}{32} & 3 & \multirow{2}{*}{2,101.6} & 2,612.4 & 2,626.8 & \textbf{3,006.2} & 3,000.4 & $-$0.19 [$-$0.60, +0.12] &  \\
 & 6 &  & 2,458.7 & 2,554.2 & 2,569.9 & \textbf{2,667.7} & \textbf{+3.81} [+3.20, +4.44] & \multirow{-2}{*}{$-$0.19 [$-$0.74, +0.53]} \\
\bottomrule
\end{tabular}
\par\smallskip
\setlength{\tabcolsep}{12.18pt}
\begin{tabular}{crrr>{\columncolor{lsTealWash}}r>{\columncolor{lsTealWash}}r>{\columncolor{lsTealWash}}r}
\toprule
 & \multicolumn{3}{c}{Frozen prefixes, total commits at $w{=}6$} & \multicolumn{3}{c}{Live Forest vs.\ Global Path (\%)} \\
\cmidrule(lr){2-4} \cmidrule(lr){5-7}
$B$ & Global Chain & Optimal paths & Global Forest & \multicolumn{1}{r}{Commits, $w{=}6$} & \multicolumn{1}{r}{Rate, $w{=}6$} & \multicolumn{1}{r}{Peak rate} \\
\midrule
4 & 1,855 & 1,851 & \textbf{1,915} & +7.49 & \textbf{+8.82} & \textbf{+6.10} \\
8 & 3,647 & 3,675 & \textbf{3,820} & +4.69 & \textbf{+5.40} & \textbf{+1.45} \\
\bottomrule
\end{tabular}
}
\caption{\textbf{Forest leads at six slots per request and retains a peak advantage on small batches.} Four-pass TML-varloop (2DSD DFlash-2, held-out $T_{2B}$, 6 batches$\times$24 steps). Top: decode rates and Forest gains over the fastest control at fixed width and at each policy's best width, re-selected per resample (Appendix Tables~\ref{tab:app_est} and~\ref{tab:app_e4_curve}). Bottom: separate frozen commits at $w{=}6$ and live decode gains over Global Path (Appendix Table~\ref{tab:app_pstar}).}
\label{tab:batch}
\end{table*}

\paragraph{Models and workloads.}
We run two 26.4B Looped MoEs on one H200 SXM: Inkling 2 Mini at three core passes and TML-varloop at two to eight \citep{tml2026inkling}.
Both support built-in MTP \citep{cheng2026dspark} and Inco AI DFlash-2 \citep{inco2026dflash2}, and on TML-varloop we also use the DFlash-2 weights from 2DSD \citep{kim2026twodsd}.
By default, each request takes up to eight slots with seven-step paths and three children.

\paragraph{Four matched policies.}
Crossing equal or shared budgets with chains or trees gives the four policies in Figure~\ref{fig:policy_2x2}.
All four share the drafter, scoring rule, and verifier.
For DFlash-2, we compare them at fixed width and at each policy's fastest width from three to six slots per request.

\paragraph{Paired comparisons.}
We choose each batch scoring rule by forest throughput on 48 development prompts ($D_{\text{cal}}$).
Held-out pools contain 192 TML-varloop ($T_{2B}$) and 48 Inkling 2 Mini ($T_{2A}$) prompts from GSM8K, MATH, and Spec-Bench translation and QA \citep{cobbe2021gsm8k,hendrycks2021math,lightman2024verify,xia2024unlocking}.
We time six paired batches for 24 fixed-shape steps after prefill, reserving one slot per request and counting commits even after EOS.
Queues reserve two slots and retire requests at EOS or the length limit.
Single-request transfer includes prefill on 200 GSM8K, MATH-500, HumanEval, and MT-Bench prompts \citep{chen2021humaneval,zheng2023mtbench}, using greedy decoding unless noted (Appendix~\ref{app:setting}).

\subsection{When Branching Pays}
\label{sec:exp_main}

On four-pass TML-varloop with 2DSD DFlash-2, sharing slots pays off even at tight budgets.
At three slots per request, Global Chain shifts slots to easier requests and gains \nExpBWThreeGlUlMin{}--\nExpBWThreeGlUlMax{}\% over Equal Chain, while Global Forest stays within 0.8\% of Global Chain.
At six slots per request, long chains need consecutive matches.
Swapping weak tails for near-root alternatives puts Forest \nBestCtrlWSixMinOne{}--\nBestCtrlWSixMaxOne{}\% ahead of the fastest matched control at all four batch sizes, with positive re-selected 95\% intervals (Table~\ref{tab:batch}).
The lead holds when controls pick the faster of the selected and default rules (Appendix~\ref{app:replay_robust}).

\paragraph{Could a better path close the gap?}
A second choice can lead to a stronger continuation.
We find the best path at each length in the same trees and allocate lengths jointly to obtain $P^*$.
A single path must choose between siblings, whereas a tree can keep both.
At eight requests and 48 slots, optimal paths differ from Global Chain on \nPstarBEightPdiffSteps{} of 144 frozen steps.
Across all 144 steps, they gain \nPstarBEightDeltaPc{} commits over Global Chain, while Forest adds \nPstarBEightDeltaFp{} more over optimal paths.
In all seven TML-varloop replays, this net commit gain over $P^*$ grows at every width step from three to six.
At six slots per request, \nPstarTmlRetScMinOne{}--\nPstarTmlRetScMaxOne{}\% of the score lead remains against $P^*$, and Forest wins every paired batch with pooled gains of \nPstarTmlFpMinOne{}--\nPstarTmlFpMaxOne{}\% (Appendix Table~\ref{tab:app_pstar}a).

\begin{table*}[t]
\centering
{\footnotesize
\renewcommand{\arraystretch}{1.00}
\setlength{\tabcolsep}{13.5pt}
\begin{tabular}{crrr>{\columncolor{lsTealWash}}r>{\columncolor{lsTealWash}}r>{\columncolor{lsTealWash}}r>{\columncolor{lsTealWash}}r}
\toprule
 & & \multicolumn{2}{c}{Chain (tok/s)} & \multicolumn{4}{c}{\method{}} \\
\cmidrule(lr){3-4} \cmidrule(lr){5-8}
$R$ & AR & Frozen & Aligned & \multicolumn{1}{r}{Rate (tok/s)} & \multicolumn{1}{r}{Tokens/step} & \multicolumn{1}{r}{vs.\ Aligned} & \multicolumn{1}{r}{vs.\ AR} \\
\midrule
\multicolumn{8}{c}{\textit{DFlash-2 weights from 2DSD}} \\
\midrule
2 & 219.0 & 155.4 & 454.0 & \textbf{492.2} & 3.87 & +8.4\% & 2.25$\times$ \\
3 & 151.8 & 347.3 & 347.3 & \textbf{377.2} & 3.93 & +8.6\% & 2.48$\times$ \\
4 & 112.0 & 232.6 & 269.0 & \textbf{290.4} & 3.93 & +8.0\% & 2.59$\times$ \\
5 & 96.7 & 203.4 & 232.5 & \textbf{256.5} & 3.96 & +10.3\% & 2.65$\times$ \\
6 & 80.3 & 172.9 & 200.1 & \textbf{217.8} & 3.92 & +8.9\% & 2.71$\times$ \\
7 & 70.8 & 152.8 & 175.5 & \textbf{191.4} & 3.92 & +9.0\% & 2.70$\times$ \\
8 & 61.5 & 134.8 & 156.6 & \textbf{171.3} & 3.94 & +9.4\% & 2.79$\times$ \\
\midrule
\multicolumn{8}{c}{\textit{Built-in MTP Drafter}} \\
\midrule
2 & 217.3 & 233.2 & 367.6 & \textbf{398.0} & 3.23 & +8.3\% & 1.83$\times$ \\
3 & 146.8 & 270.5 & 270.5 & \textbf{291.9} & 3.26 & +7.9\% & 1.99$\times$ \\
4 & 113.8 & 180.5 & 220.9 & \textbf{238.1} & 3.27 & +7.8\% & 2.09$\times$ \\
5 & 92.5 & 151.6 & 184.2 & \textbf{199.3} & 3.28 & +8.2\% & 2.15$\times$ \\
6 & 78.2 & 130.7 & 157.8 & \textbf{172.3} & 3.29 & +9.2\% & 2.20$\times$ \\
7 & 67.7 & 114.9 & 139.4 & \textbf{151.2} & 3.26 & +8.5\% & 2.23$\times$ \\
8 & 59.5 & 101.9 & 123.4 & \textbf{134.2} & 3.25 & +8.7\% & 2.25$\times$ \\
\bottomrule
\end{tabular}
}
\caption{\textbf{Stage alignment restores depth transfer and \method{} trees beat aligned chains across seven depths.} End-to-end tokens/s on 200 TML-varloop prompts (2DSD uses dev-selected uncapped $\tau_c{=}2.5$, MTP uses fixed Softcap $\tau_c{=}1.0$). Frozen clips out-of-range readouts, Aligned tracks each readout by stage, and depths six through eight exceed midtraining (Appendix Table~\ref{tab:app_align}).}
\label{tab:main}
\end{table*}

\paragraph{Live optimal-path decoding.}
Global Path runs this single-path optimizer online with the same drafter and verifier.
For four and eight requests, Forest beats Global Path at every tested width and at peak throughput (Table~\ref{tab:batch}).
Most of the six-slot speedup comes from committing \nLiveGpBFourWSixCommitPctOne{}\% and \nLiveGpBEightWSixCommitPctOne{}\% more tokens per step (Appendix Table~\ref{tab:app_pstar}b).

\paragraph{How wide should the forest be?}
Replacing a tail reuses a slot, whereas widening adds work at every pass.
At eight requests, Proposition~\ref{prop:branch_criterion} triggers on \nPstarBEightWThreeNeedSteps{} of 144 frozen steps at width three and \nPstarBEightNeedSteps{} at six.
At width six, Forest gains \nBridgeBEightTokAdd{} commits per step over Global Chain and needs only \nBridgeBEightCostTok{} to break even (Equation~\eqref{eq:throughput_law}).
From 32 to 48 slots, commits rise \nSFourteenBEightWideCommitPct{}\% while step time rises \nSFourteenBEightWideTimePct{}\%. Throughput peaks at 32 (Figure~\ref{fig:width_law}a).

Global Chain and Forest peak at the same width in seven of eight sweeps (Figure~\ref{fig:width_law}b).
Reusing Chain's width in leave-one-batch-out tests changes pooled Forest throughput under \nLooChainWidthMaxAbsCeil{}\% versus tuning Forest separately.
At four-pass peaks, Forest leads small batches and nearly ties on larger ones (Table~\ref{tab:batch}, Appendix~\ref{app:width_law}).

\paragraph{Serving bursts.}
At both TML-varloop loads, wide Forest beats wide Global Chain on all twelve seeds.
Wide Equal Tree has similar throughput and lower P95 time per output token, while Forest delivers the first token sooner and cuts P95 completion time \nBThreeHvyPnineFiveEtwoEDropOne{}--\nBThreeModPnineFiveEtwoEDropOne{}\% below Equal Tree.
On Inkling 2 Mini, wide global policies nearly tie and beat equal splits (Appendix Table~\ref{tab:app_async}).

\subsection{Transferring Across Loop Depths}
\label{sec:single}

\begin{figure}[t]
  \centering
  \includegraphics[width=\columnwidth]{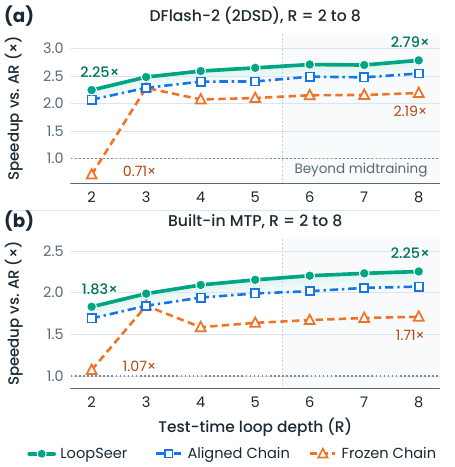}
  \caption{\textbf{The two chains coincide at three passes and diverge as depth changes.} Speedup over AR on TML-varloop for (a) 2DSD DFlash-2 and (b) MTP. Shading marks depths beyond midtraining.}
  \label{fig:depth_transfer}
\end{figure}

Single-request transfer removes reallocation across requests. Two chains isolate alignment, while adding branches to the aligned chain measures the value of a tree (Table~\ref{tab:main}).
Frozen keeps three-pass indices, whereas Aligned follows physical layers.
At two passes, three frozen 2DSD readouts clip to one coda layer, and restoring them lifts chain throughput from \nRTwoDfRawInt{} to \nRTwoDfAlnInt{} tokens/s.
Beyond three passes, MTP and Inco AI recover most of the gain by aligning the final core and post-norm readouts while keeping the interior readout fixed (Appendix Table~\ref{tab:app_align}c).
Both aligned chains in Figure~\ref{fig:depth_transfer} more than double AR even beyond midtraining depth.

\begin{figure*}[t]
  \centering
  \includegraphics[width=\textwidth]{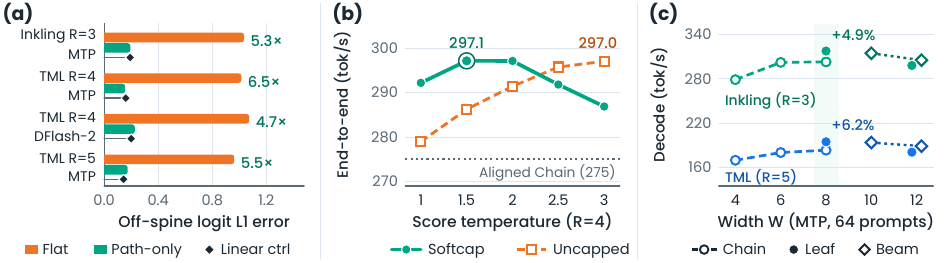}
  \caption{\textbf{Path isolation controls logit error, while scoring and drafting cost shape throughput.} (a) Off-spine logit error (parent not in preceding slot), with diamonds showing separate BF16 linear controls. (b) Score-temperature sweep on four-pass TML-varloop (2DSD DFlash-2) vs.\ Aligned Chain. (c) MTP width sweep comparing Chain, Leaf, and Beam topologies.}
  \label{fig:ablations}
\end{figure*}

\paragraph{Branching across drafters.}
At three passes, both chains read identical features, so the gain comes from branching when the first choice misses.
Trees beat aligned chains in all four domains at every depth in Table~\ref{tab:main} for both drafters.
Inco AI DFlash-2 uses different readouts and also gains from branching across all seven TML-varloop depths.
On Inkling 2 Mini, \method{} reaches \nInkMtpSpd{}$\times$ AR with MTP and \nIncoInkSpd{}$\times$ with Inco AI DFlash-2, beating aligned chains by \nInkMtpGain{}\% and \nReviewIncoNative{}\% (Appendix Table~\ref{tab:app_align}b).

\paragraph{Comparing engines.}
Native 2DSD takes intermediate exits, whereas \method{} uses the same DFlash-2 weights to verify full-pass trees with \mbox{softcapped} scores.
With prefill included, \method{} leads in tokens per second by \nBTwoRThreePostVsTdAbsOne{}\% at three passes and \nBTwoRFivePostVsTdAbsOne{}\% at five, with a near tie at four.
Speedup also depends on each engine's AR rate: our AR runs 5--9\% faster, so \method{} leads in relative speedup at three passes and 2DSD at four and five (Appendix Table~\ref{tab:2dsd}).

\subsection{What Makes the Gain Possible?}
\label{sec:exp_ablations}

\paragraph{Keeping siblings apart.}
A flat convolution can read a sibling in place of an ancestor even with a correct attention mask (Figure~\ref{fig:arch}b).
Gathering the right history at each pass cuts mean absolute logit error by up to \nSconvRatioMax{}$\times$ where the parent is not adjacent in memory, bringing residual error close to that of separate linear controls (Figure~\ref{fig:ablations}a).

\paragraph{Ranking paths.}
Scoring matters because a short detour competes with a longer continuation.
Changing the temperature rescales every factor in the longer path's score and can reverse their order even when all sibling rankings stay fixed.
The best temperature shifts when we remove the softcap, while peak throughput barely changes (Figure~\ref{fig:ablations}b).
On the batch development split, throughput and path calibration favor the same rule for both TML-varloop drafters and different rules for Inkling 2 Mini (Appendix Table~\ref{tab:app_calib}a).
With the same default softcap at unit temperature, trees beat aligned chains by \nSThirteenScOneSrMinOne{}--\nSThirteenScOneSrMaxOne{}\% across all 23 greedy settings.

\paragraph{Paying for a branch.}
The cost of a branch depends on how the drafter expands the tree.
DFlash-2 scores alternatives in parallel and adds at most 0.02\,ms of draft time in batch profiles (Appendix Table~\ref{tab:app_breakdown}a), whereas MTP expands in waves whose step cost grows with depth.
At width eight, a Leaf tree adds second choices to a chain and improves MTP throughput on both targets, whereas at width twelve a multi-parent Beam tree overtakes Leaf (Figure~\ref{fig:ablations}c).
On wide held-out TML-varloop batches, MTP Forest beats Global Chain by \nSThirteenMtpBSixteenWideGfGlOne{}--\nSThirteenMtpBEightWideGfGlOne{}\%, while against Equal Tree the extra commits nearly offset the cost of deeper expansion (Appendix Table~\ref{tab:app_batch_all}b).

\subsection{Generation Quality and Sampling}
\label{sec:exp_quality}

Across eight FP32 tests, all \nFpEightEmitted{} emitted tokens match sequential AR.
On Inkling 2 Mini, fixing expert choices to match AR cuts peak logit error by over three orders of magnitude, while TML-varloop has no route flips (Appendix Table~\ref{tab:app_exact}).

In reduced precision, batched \method{} and batched AR each solve \nBatQualTotGf{} of 564 GSM8K, MATH-500, and HumanEval+ \citep{liu2023evalplus} problems, with a \nBatQualMacroPpOne{}\,pp macro difference.
Full sequences match on 16\% of prompts, about as often as between single-request and batched AR.
Paired 95\% intervals for the macro gap span zero here, in both calibrated single-request tests, and across pooled default runs (Appendix Table~\ref{tab:app_accuracy}).

Under sampling, direct-draw Forest beats direct-draw Global Chain by \nSSixASixGfGc{}--\nSSixAOneGfGc{}\% on wide eight-request batches.
On single requests, direct-draw trees beat direct-draw chains at both temperatures, with 95\% intervals against linear rejection spanning zero (Appendix Table~\ref{tab:app_stoch}).

\section{Conclusion}
\label{sec:conclusion}

The value of a branch depends on the continuation it replaces.
For strictly decreasing path scores, a test on greedy chains tells us when every score-optimal forest must branch, even against optimal single-path allocations.
\method{} aligns draft features across up to eight passes and verifies shared forests pass-synchronously with branch-isolated convolution histories.
On Looped MoEs, reallocating slots captures most of the gain at tight budgets.
Wider budgets give branches more chances to replace weak tails, but the fastest forest often uses fewer slots.
The fastest tested chain width provides a practical starting point for the forest.

\clearpage
\section*{Limitations}
\label{sec:limitations}

Both evaluated checkpoints belong to the 26.4B Inkling Looped MoE family and are timed on a single H200 SXM (without multi-GPU parallelism), and alternative runtimes such as vLLM or SGLang \citep{kwon2023vllm,zheng2024sglang} may shift verification latency relative to drafting.
The batched sweeps cover up to 32 requests and use a single DFlash-2 draft block (or up to seven MTP expansion waves) of at most seven predictions per request, so longer chains would require additional drafting rounds.

Propositions~\ref{prop:branch_criterion} and~\ref{prop:gap_monotone} govern fixed prefixes, whereas live generation updates both prefixes and step time.
Theorem~\ref{thm:tvd0} assumes exact arithmetic and deterministic token-wise routing without capacity drops.
While all tested FP32 runs match sequential AR token-for-token (Appendix Table~\ref{tab:app_exact}), finite-precision arithmetic and altered batch or tree tensor shapes can still introduce floating-point and near-tie routing differences, especially in native reduced precision, akin to batched versus single-request AR (Appendix~\ref{app:exact}).
Our reduced-precision quality evaluations cover English math and code benchmarks.

\section*{Ethical Considerations}
\label{sec:ethics}

\method{} accelerates existing open-weight language models without training new weights.
Under the assumptions of Theorem~\ref{thm:tvd0}, it preserves sequential target conditionals and inherits the underlying model's existing risks, whereas finite-precision execution can alter individual outputs.
Appendix~\ref{app:licenses} lists model licenses and benchmark sources.

\bibliography{references}

\clearpage
\appendix
\paragraph{Guide to the Appendices.}
We cover implementation and protocols (Appendix~\ref{app:setting}), formal proofs (Appendix~\ref{app:proof}), batched score-to-throughput diagnostics and width sweeps (Appendix~\ref{app:score_to_tput}), cross-drafter transfer, queues, engines, and scoring (Appendix~\ref{app:transfer}), and exactness, quality, and sampling (Appendix~\ref{app:exact}).

\section{Implementation and Evaluation}
\label{app:setting}

\subsection{Decoding Loop and Runtime}
\label{app:runtime}

Algorithm~\ref{alg:loopseer} describes one step of decoding.
Each entry $e=(b,u,p,j,s)$ identifies a candidate $u$ by its request $b$, parent $p$ and token, and records its depth $j$ and path score $s$.
The frontier $\mathcal{F}$ contains children of selected nodes.
\textsc{PopBest} removes the highest-ranked eligible entry under $\succ$, ordered by descending path score, then ascending depth and a fixed request--node order.

For a finite tree $\mathcal{T}_b$, set $m_b=\min(m,|\mathcal{T}_b|)$ with $\sum_b m_b \le T \le \sum_b \min(W_{\max},|\mathcal{T}_b|)$.
Selection first serves requests below their floor and then fills remaining slots up to each cap.
Batched MTP expands selected parents in parallel waves (Lemma~\ref{lem:topk_forest}), whereas single-request MTP expands one parent at a time on GPU.
For DFlash-2, each request proposes sixteen tokens per offset, scores them under each selected parent, and runs GPU local best-first selection to keep up to $W_{\max}$ nodes before host merging, breaking exact ties deterministically while preserving prefix closure and optimal $F^*$ under Equation~\eqref{eq:forest_obj}.

\textsc{Accept} follows greedy choices or direct target draws until a mismatch, an end token, or remaining length limit $L_b^{\text{rem}}$ reaching zero.
\textsc{Compact} extends per-pass KV and ShortConv histories along the visited path $P_b$ and updates the drafter context from its accepted readouts ($\text{Feat}_b$).
If generation continues, the target token predicted at the end of $P_b$ becomes the next root.

\begin{algorithm}[t]
\caption{One \method{} Verification Step}
\label{alg:loopseer}
\footnotesize
\raggedright
\begin{algorithmic}[1]
\Require Roots $r_b$, states $H_b{=}(\text{KV}_b,\text{Conv}_b,\text{Feat}_b)$, limits $L_b^{\text{rem}}$
\Require Streams $\omega_b$, $T, m, W_{\max}, d_{\max}, R, a(R), k_b, \tau, \tau_c$
\Procedure{Expand}{$b, p$}
  \State $j \gets d(p) + 1$
  \State $q \gets \textsc{Draft}(H_b, \mathrm{path}(p), j, \tau_c)$
  \For{$x \in \operatorname{Top}_{k_b}(q)$}
    \State $u \gets \textsc{Child}(p, x)$
    \State $s \gets \hat{s}(p)\,q(x)$
    \State Insert $(b, u, p, j, s)$ into $\mathcal{F}$
  \EndFor
\EndProcedure
\State $\mathcal{F} \gets \emptyset$
\For{$b = 1, \dots, B$}
  \State $S_b \gets \{r_b\}$, $d(r_b) \gets 0$, $\hat{s}(r_b) \gets 1$
  \If{$T > B \land d_{\max} > 0 \land W_{\max} > 1$}
    \State \Call{Expand}{$b, r_b$}
  \EndIf
\EndFor
\For{$t = 1, \dots, T - B$}
  \State $\mathcal{E} \gets \{e \in \mathcal{F} : |S_{e.b}| < m_{e.b}\}$
  \If{$\mathcal{E} = \emptyset$} $\mathcal{E} \gets \{e \in \mathcal{F} : |S_{e.b}| < W_{\max}\}$ \EndIf
  \If{$\mathcal{E} = \emptyset$} \textbf{break} \EndIf
  \State $(b, u, p, j, s) \gets \textsc{PopBest}(\mathcal{F}, \mathcal{E}, \succ)$
  \State $S_b \gets S_b \cup \{u\}$, $\pi(u) \gets p$, $d(u) \gets j$, $\hat{s}(u) \gets s$
  \If{$t < T{-}B \land |S_b| < W_{\max} \land j < d_{\max}$}
    \State \Call{Expand}{$b, u$}
  \EndIf
\EndFor
\State Build masks $M$, logical positions $P_{\text{pos}}$, lags $\Lambda$
\State $\{p_{\text{tgt}}, \tilde{H}_b\} \gets \textsc{VerifySync}(\{S_b\}, \{H_b\}, R, a(R), M, P_{\text{pos}}, \Lambda)$
\For{$b = 1, \dots, B$}
  \State $(P_b, y_b, \text{done}_b) \gets \textsc{Accept}(S_b, p_{\text{tgt}}, \tau, L_b^{\text{rem}}, \omega_b)$
  \State $\textsc{Compact}(H_b, \tilde{H}_b, P_b)$
  \If{$\text{done}_b$} release $b$ \textbf{else} $r_b \gets y_b$ \EndIf
\EndFor
\end{algorithmic}
\end{algorithm}

\paragraph{Checkpoints.}
Table~\ref{tab:app_specs} summarizes the targets, both using DSpark-style built-in MTP heads \citep{cheng2026dspark}.
We use TML-varloop configuration \texttt{657b53b} and model card \texttt{91a57fe}, pairing it with 2DSD DFlash-2 (\texttt{30f34e6}) and using Inco AI DFlash-2 (\texttt{4f9088e}) on both targets \citep{kim2026twodsd,inco2026dflash2}.

\paragraph{Runtime.}
We use Python~3.12.12, Transformers~5.17.0, PyTorch~2.11.0+cu130 with CUDA~13.0.96, and Triton~3.6.0 for the custom path kernels.
The 2DSD fork of vLLM~v0.26.0 supplies the \texttt{moe\_wna16\_marlin\_gemm} kernel, reading routed expert weights in NVFP4 for the first twenty layers and MXFP8 for the last four.
Attention, router, and vocabulary projections use BF16, while the router selects experts from FP32 scores.

For Table~\ref{tab:app_exact}, both the verifier and sequential target use dequantized FP32 weights with tensor-core rounding disabled.
We also reorder BF16 draft trees or insert a sibling to test compaction of noncontiguous paths.

\begin{table}[t]
\centering
{\footnotesize
\setlength{\tabcolsep}{0pt}
\begin{tabular*}{\columnwidth}{@{\extracolsep{\fill}}lr@{}}
\toprule
Specification & Value \\
\midrule
Target checkpoints & Inkling 2 Mini / TML-varloop \\
Backbone / 1-pass active & 26.4B / 3.4B (+1.0B/pass) \\
Active at $R{=}2,3,4,5$ & 4.4B / 5.4B / 6.4B / 7.4B \\
Layers Prelude / Core / Coda & 6 / 12$\times R$ / 6 \\
Hidden / Vocab. & 2,304 / 200,058 (201,024 pad.) \\
MoE experts / FFN width & 128 top-8 / 1,152 \\
Checkpoint footprint & 20.16\,GB \\
\midrule
Built-in MTP head (separate) & 317.9M / 0.64\,GB (0M ext.) \\
DFlash-2 (2DSD) & 555.8M / 1.11\,GB \\
DFlash-2 (Inco AI) & 495.0M / 0.99\,GB \\
Default horizon / cap & $d_{\max}{=}7$, $W_{\max}{=}8$, $k_b{=}3$ \\
\bottomrule
\end{tabular*}
}
\caption{\textbf{Model and drafter dimensions.} Active counts include every core pass. The checkpoints contain the MTP head.}
\label{tab:app_specs}
\end{table}

\begin{table}[t]
\centering
{\footnotesize
\setlength{\tabcolsep}{0pt}
\begin{tabular*}{\columnwidth}{@{\extracolsep{\fill}}ccc@{}}
\toprule
$R$ & MTP / DFlash-2 (Inco AI) & DFlash-2 (2DSD) \\
\midrule
$2$ & $(5, 23, 29, 36)$ & $(2, 19, 24, 29, 34)$ \\
$3$ (Ref.) & $(5, 23, 41, 48)$ & $(2, 31, 36, 41, 46)$ \\
$4$ & $(5, 35, 53, 60)$ & $(2, 43, 48, 53, 58)$ \\
$5$ & $(5, 35, 65, 72)$ & $(2, 55, 60, 65, 70)$ \\
\midrule
$6$ & $(5, 47, 77, 84)$ & $(2, 67, 72, 77, 82)$ \\
$7$ & $(5, 47, 89, 96)$ & $(2, 79, 84, 89, 94)$ \\
$8$ & $(5, 59, 101, 108)$ & $(2, 91, 96, 101, 106)$ \\
\bottomrule
\end{tabular*}
}
\caption{\textbf{Zero-indexed stage-locked layer-entry visits from Equation~\eqref{eq:semantic_remap}.} The reference depth is $R_{\text{ref}}{=}3$. The terminal index $N(R)$ denotes post-norm output.}
\label{tab:app_taps}
\end{table}

\subsection{Feature Alignment Across Depths}
\label{app:taps}

Let $L_{\text{pre}}$, $L_{\text{core}}$, and $L_{\text{coda}}$ be the prelude, core, and coda layer counts ($6$, $12$, and $6$ in our targets), so an $R$-pass forward makes $N(R){=}L_{\text{pre}}{+}R L_{\text{core}}{+}L_{\text{coda}}$ layer visits.
Given a reference readout at depth $R_{\text{ref}}{=}3$ with architectural stage, reference core pass $p_{j,\text{ref}}$, and physical layer offset $\delta_j$, \method{} maps each readout to depth $R$ via
\begin{equation}
a_j(R) = \begin{cases}
  \delta_j, & \text{prelude}, \\
  L_{\text{pre}}{+}p_j(R)L_{\text{core}}{+}\delta_j, & \text{core}, \\
  L_{\text{pre}}{+}R L_{\text{core}}{+}\delta_j, & \text{coda},
\end{cases}
\label{eq:semantic_remap}
\end{equation}
with post-norm output included at $\delta_j{=}L_{\text{coda}}$, $p_j(R){=}0$ for pass-zero core readouts, $p_j(R){=}R{-}1$ for final-pass core readouts, and interior core readouts ($0 < p_{j,\text{ref}} < R_{\text{ref}}{-}1$) mapped via $p_j(R){=}\operatorname{clip}(\lfloor (p_{j,\text{ref}}{+}0.5)\,R / R_{\text{ref}} \rfloor,\, 0,\, R{-}1)$.
For example, visit $41$ at $R_{\text{ref}}{=}3$ is the final core layer ($\delta_j{=}11$, $p_{j,\text{ref}}{=}2$), which moves to visit $6{+}3{\times}12{+}11{=}53$ at $R{=}4$ while prelude visit $5$ remains fixed.
Table~\ref{tab:app_taps} lists all zero-based layer entries from Equation~\eqref{eq:semantic_remap}.

At $R{=}2$ ($N(2){=}36$, where visit 35 is the final coda entry and 36 is the post-norm output), the frozen controls use $(2,31,35,35,35)$ for 2DSD, $(5,23,36,36)$ for MTP, and $(5,23,35,36)$ for Inco AI.

The proportional baseline rescales non-terminal reference readouts linearly as $r_j{=}a_j(R_{\text{ref}}) N(R)/N(R_{\text{ref}})$ and $a_j^{\text{prop}}(R){=}\operatorname{clip}(\operatorname{round}(r_j), 0, N(R){-}1)$ using round-half-to-even while keeping the terminal post-norm readout at $N(R)$ for MTP and Inco AI DFlash-2.
As the sole exception, the two-pass Inco AI control uses 30 for its third readout, giving $(4,17,30,36)$ versus $(4,17,31,36)$ for MTP.

To isolate the interior-pass readout of Equation~\eqref{eq:semantic_remap}, Appendix Table~\ref{tab:app_align}c tests \emph{final-only} locking alongside \emph{penultimate} locking.
Final-only locking freezes the interior readout at its reference visit for deeper runs and places it on pass zero at $(5,11,29,36)$ for two passes while locking prelude, final pass, and post-norm, whereas penultimate locking places it on pass $R{-}2$ at five passes and deeper.

\subsection{Candidate Support and Scoring}
\label{app:scoring}

MTP applies a parent-specific bias before softcapping and normalizing over the full vocabulary, with one base forward pass supplying the inputs to subsequent expansions.
DFlash-2 extracts the sixteen highest base logits $b_t(c)$ per horizon offset $t$ over candidate pool $C_t$ together with a rank-256 modulation vector $g_t$, computing parent-conditioned logits
\[
  z_t(u)_c = b_t(c) + \big\langle \mathbf{e}_{\text{succ}}(c) \odot g_t,\; \mathbf{e}_{\text{pred}}(u) \big\rangle,
\]
where $\mathbf{e}_{\text{pred}}$ and $\mathbf{e}_{\text{succ}}$ are the drafter's predecessor and successor token embeddings.
Carrying the checkpoints' configured logit softcap of 30 \citep{kim2026twodsd,inco2026dflash2} into scoring at score temperature $\tau_c$ yields
\begin{equation}
  q(c \mid u) = \mathrm{softmax}_{C_t}\!\big(\tfrac{30}{\tau_c}\tanh(z_t(u)/30)\big)_c,
  \label{eq:softcap_score}
\end{equation}
while uncapped scoring omits the softcap and uses $\operatorname{softmax}_{C_t}(z_t(u)/\tau_c)$.
Both drafters retain pre-pruning normalized edge probabilities without renormalizing over kept children, and we keep up to three children per node by default ($k_b{=}3$).
Equation~\eqref{eq:softcap_score} leaves sibling order and single-request greedy chains unchanged, while changing how a runner-up ranks against a deeper continuation.
We select the main batch scoring rules before timing the held-out sets.
For each of three target--drafter pairs we test ten rules on 48 prompts from $D_{\text{cal}}$ at $B{=}8, w{=}6$, comparing scores with and without the softcap at $\tau_c{\in}\{1.0,1.5,2.0,2.5,3.0\}$.
We maximize pooled Global Forest decode throughput, breaking ties within 0.25\% in favor of the softcap and then the smaller temperature.
This locks uncapped $\tau_c{=}2.5$ for TML-varloop with 2DSD, and Softcap $\tau_c{=}1.5$ for TML-varloop with MTP and Inkling 2 Mini with Inco AI (Table~\ref{tab:app_calib}a).
Tables abbreviate uncapped and softcapped scores as U and SC followed by the temperature.

The main held-out batches, burst queues, live Global Path runs, and calibrated quality tests use these locked rules.
For single requests the selected rules apply to TML-varloop with 2DSD in Table~\ref{tab:main} and to Inkling 2 Mini with Inco AI, whereas the seven-depth TML-varloop MTP and Inco AI sweeps use Softcap $\tau_c{=}1.0$.
Tables~\ref{tab:app_est}b and~\ref{tab:app_align}a and Appendix~\ref{app:batch_queues} include same-session controls at this fixed rule.
With the 2DSD drafter, stage profiles, timing-pool replays, 64-step checks, long generations, batched sampling, and the Softcap arm of Table~\ref{tab:2dsd} use Softcap $\tau_c{=}1.5$.
Table~\ref{tab:app_pstar}a lists each replay rule, and single-request sampling sets the Softcap score temperature to the sampling temperature.

\subsection{Hardware and Timing Controls}
\label{app:hw_controls}

\paragraph{Measurement.}
We time each paired shard on the same NVIDIA H200 SXM after untimed warmup.
The development sweep, held-out runs, calibrated quality tests, and FP32 route checks use a single OpenMP thread with NUMA-local pinning where available, and NVML logs confirm zero thermal or power-limit throttling.
We estimate a total of 180 H200 GPU-hours, including about 68 for the reported evaluations and the rest for development, tuning, and reruns.

Full throughput includes prefill and counts all generated tokens.
Post-first throughput in Table~\ref{tab:app_stoch}a omits each prompt's first token while charging prefill time.
Decode throughput excludes both prefill and the first token.
In frozen-prefix replays each request contributes one new prediction at the pending root plus one per matched child.
For the native 2DSD comparison, we use its intermediate review passes with $k{=}8$, where review schedules after core passes are $(1,2)$ for three passes, $(2)$ for four, and $(2,4)$ for five.

\paragraph{Disjoint calibration and held-out splits.}
We split prompts by use: 32 for untimed warmup ($D_{\text{warm}}$), 48 for rule selection ($D_{\text{cal}}$), 48 for held-out tests on Inkling 2 Mini ($T_{2A}$), and 192 for held-out tests on TML-varloop ($T_{2B}$).
Each development batch of eight contains three questions from GSM8K, three from the MATH training split, and one each from Spec-Bench German-to-English translation and English QA.
Test batches balance all four domains equally (1:1:1:1), using MATH-500 for math competition problems.
The four splits share no normalized problem text or rendered token sequence with one another or with our 200-prompt timing and 564-task quality pools.

\paragraph{Timing prompts.}
In the 200-prompt single-request timing pool, we interleave 50 prompts each from GSM8K, MATH-500, HumanEval, and first-turn MT-Bench (items 81--130) from Spec-Bench \citep{xia2024unlocking}, setting the system-prompt effort to \texttt{0.9} on GSM8K and \texttt{0.2} elsewhere while keeping loop depth, sampling temperature, and generation limit independent of effort.
For 200-prompt transfer runs, we use four order-balanced blocks of 50 prompts and stop at EOS or 512 generated tokens.
Table~\ref{tab:app_long_seq} uses 32 MATH-500 prompts with a 2,048-token limit at effort \texttt{0.5}.

\paragraph{Fixed batches.}
Table~\ref{tab:batch}'s upper panel takes the endpoint widths from the paired sessions in Table~\ref{tab:app_e4_curve}a.
After warmup on $D_{\text{warm}}$, we take the first $6B$ prompts of $T_{2B}$ in six contiguous batches, timing four order-balanced ABBA repeats of 24 decode steps with $m{=}1$, a shared AR baseline, and same-session Softcap $\tau_c{=}1.0$ controls at $w{\in}\{3,6\}$.
The separate 64-step checks in Table~\ref{tab:app_est} use interleaved timing-pool entries $[24,88)$ for $B{=}4$ and $[48,176)$ for $B{=}8$, and extend each domain to 80 entries over $[24,80)$ for 224 prompts at $B{=}16$.

We hold batch size and the number of decode steps fixed to measure throughput at a fixed shape, counting all decoded tokens after prefill (including continuations after EOS).
Natural EOS retirement is evaluated in the burst queues below.
The lower panel of Table~\ref{tab:batch} summarizes the separate replay and live runs of Table~\ref{tab:app_pstar}.
Stage breakdowns in Table~\ref{tab:app_breakdown}a use two order-balanced repeats on four timing-pool batches.

\paragraph{Burst queues.}
We replay twelve bursts of four requests with exponential inter-burst gaps across seeds 1001--1012.
Mean gaps under moderate and heavy load are 220 and 64\,ms for TML-varloop on the first 48 balanced $T_{2B}$ prompts (Table~\ref{tab:app_async}a, uncapped $\tau_c{=}2.5$) and 180 and 60\,ms for Inkling 2 Mini with Inco AI on $T_{2A}$ (Table~\ref{tab:app_async}b, Softcap $\tau_c{=}1.5$).
Each trace uses a fixed prompt order and two runs per policy and arrival seed, admitting up to $B_{\max}{=}8$ active requests in FIFO order and retiring each at EOS or 192 generated tokens.
Equal policies rotate any integer remainder $T \bmod B$ across active requests.

The queue clock sums measured prefill, decode, and slot-swap times plus idle gaps through final completion.
System throughput counts all generated tokens including each request's first over total makespan.
TTFT measures time from arrival to first token, and TPOT divides the remaining time by the number of subsequent tokens (minimum divisor one).
We compute P95 TPOT and arrival-to-completion time within each trace before averaging percentiles over repeats and seeds.

For active batch sizes $1$ through $8$, the budgets in positions are $T_{\text{narrow}}{=}(8,12,15,20,20,24,24,24)$ and $T_{\text{wide}}{=}(8,12,18,24,30,36,42,48)$, and Global policies reserve $m{=}2$ positions per request.

\paragraph{Controls.}
We use greedy decoding by default and also test unit target sampling temperature ($\tau{=}1$) in Table~\ref{tab:app_exact}.
Table~\ref{tab:app_stoch} varies the target sampling temperature $\tau$ between $0.6$ and $1.0$, with batched runs in panel~(b) starting from a shared greedy first token per request.
Table~\ref{tab:app_calib} varies the drafter's score temperature while holding target decoding fixed.

Local sampling without replacement (Local WOR) uses ordered Gumbel top-two draws with $\alpha=0.60+0.32\max q$ to build a width-eight tree, followed by sequential residual rejection.
In Figure~\ref{fig:ablations}c (64 prompts, 256-token limit, decode rate), Leaf attaches second choices along the primary chain, and Beam retains a competing parent at each depth.

\paragraph{Task accuracy.}
We grade 200 problems each from GSM8K and MATH-500, together with all 164 HumanEval+ tasks.
The generation limit is 512 tokens at effort \texttt{0.2}.
We use a modified polynomial-root check on \texttt{HumanEval/32} and a twelve-second subprocess timeout.

\paragraph{Paired comparisons.}
We sum tokens and elapsed time before dividing, except for queues, where we weight traces and seeds equally.
We enumerate all $6^6{=}46{,}656$ ordered resamples for the six-batch held-out runs in Tables~\ref{tab:batch}, \ref{tab:bridge}, \ref{tab:app_pstar}, \ref{tab:app_est}, \ref{tab:app_e4_curve}, and~\ref{tab:app_batch_all}, and for the timing-pool MTP rows in Table~\ref{tab:app_batch_all}b.
The remaining batch comparisons in Tables~\ref{tab:app_est} and~\ref{tab:app_batch_all}a use 4,000 paired batch resamples, and formal prompt-level comparisons use 4,000 paired prompt resamples.
For burst queues (Table~\ref{tab:app_async}), we report exact two-sided sign-flip $p$-values across the twelve arrival seeds.

\subsection{Licenses and Release}
\label{app:licenses}

Inkling 2 Mini and TML-varloop use Apache-2.0 alongside Thinking Machines Lab's Model Acceptable Use Policy.
2DSD, both external DFlash-2 drafters, HumanEval+, Spec-Bench, and FastChat \citep{zheng2023mtbench} use Apache-2.0.
The GSM8K, HumanEval, and MATH repositories list MIT licenses.
\method{} uses existing weights without training.
Our inference engine, Triton kernels, and evaluation scripts are publicly available at \url{https://github.com/Susuguro/LoopSeer}.

\section{Formal Proofs}
\label{app:proof}

Table~\ref{tab:app_notation} collects the notation shared with Section~\ref{sec:method}, where $q_b(v)$ abbreviates the conditional probability of $v$ given its parent on request $b$.
We establish constrained forest optimality, the single-slot exchange criterion and absolute-gap budget monotonicity, and causal equivalence to sequential decoding.

\begin{table*}[t]
\centering
{\scriptsize
\renewcommand{\arraystretch}{0.95}
\setlength{\tabcolsep}{0pt}
\begin{tabular*}{\textwidth}{@{\extracolsep{\fill}}ll@{\hspace{10pt}}ll@{}}
\toprule
Symbol & Definition & Symbol & Definition \\
\midrule
$L_{\text{pre}}, L_{\text{core}}, L_{\text{coda}}$ & Prelude, core, and coda depths & $B, T, w, W_{\max}$ & Batch size, position budget, $T/B$, request cap \\
$R, R_{\text{ref}}, N(R)$ & Test loops, ref.\ loops, total visits & $m, d_{\max}, k_b$ & Position floor, horizon, branching factor \\
$p_{j,\text{ref}}, \delta_j, a_j(R)$ & Ref.\ pass, offset, aligned readout & $\mathcal{T}_b, r_b, S_b$ & Candidate tree, pending root, selected subtree \\
$v, \pi(v), d(v)$ & Tree node, parent, depth from root & $q_b(v), \hat{s}(v), E_v$ & Conditional score, cumulative score, eligible match \\
$\lambda, \theta_b, \beta_b$ & Free-chain cutoff, threshold, best branch & $L_b, L_c, \Lambda(v)$ & Committed length, conv.\ width, ancestor lag table \\
$A(S), t_{\text{ver}}, t_{\text{draft}}, t_{\text{com}}$ & Committed tokens, verify/draft/commit time & $\rho(S), \tau, \tau_c$ & Throughput rate, target temp., score temp. \\
$C, P^*, F^*$ & Primary, best single-path, forest scores & $\Delta(T)$ & Forest score minus primary-chain score \\
\bottomrule
\end{tabular*}
}
\caption{\textbf{Notation shared across Section~\ref{sec:method} and Appendix~\ref{app:proof}.} Each active request's pending root occupies one of the $T$ verification positions.}
\label{tab:app_notation}
\end{table*}

\subsection{Constrained Forest Selection}
\label{app:proof_opt}

CAST proves that global best-first selection is optimal under a fixed shared budget \citep{lee2026cast}.
AdaServe reserves capacity for latency targets before allocating the remaining slots \citep{li2025adaserve}.
Lemma~\ref{lem:topk_forest} proves optimality with per-request floors and caps and shows that parallel waves recover the same selection.
Each finite tree $\mathcal{T}_b$ has root $r_b$, depth at most $d_{\max}$ and branching factor at most $k_b$.
Assume integer bounds $1 \le m \le W_{\max}$, $|\mathcal{T}_b| \ge m$, and $Bm \le T \le \sum_b \min(W_{\max}, |\mathcal{T}_b|)$.

\begin{lemma}[Constrained Forest Selection]
\label{lem:topk_forest}
\normalfont
Use a fixed deterministic total order $\succ$ ranking nodes by non-increasing path score, then ascending depth, then a fixed request--node order.
If each conditional score lies in $[0,1]$, reserving the highest-ranked $m{-}1$ non-root nodes per request and filling the rest globally up to each cap solves Equation~\eqref{eq:forest_obj}.
Expanding in parallel waves recovers the same solution in at most $\min(d_{\max},W_{\max}{-}1)$ expansion waves followed by one final selection pass under the same order.
When scores equal eligible path-match probabilities, the solution maximizes expected commits.
\end{lemma}

\begin{proof}[Proof of Lemma~\ref{lem:topk_forest}]
\emph{Step 1 (Dropping prefix closure).}
Fix the ancestor-compatible total order $\succ$ on all non-root nodes by descending $\hat{s}(v)$, breaking ties by ascending depth $d(v)$ and deterministic request--node order.
For any feasible collection $\{S_b'\}$ with $|S_b'| = n_b \in [m, W_{\max}]$ and $\sum_b n_b = T$, replacing $S_b' \setminus \{r_b\}$ with the top $n_b{-}1$ non-root nodes of $\mathcal{T}_b$ under $\succ$ cannot decrease the objective.
Reserving each request's top $m{-}1$ non-root nodes and filling the remaining $T{-}Bm$ free slots globally in order $\succ$ subject to $|S_b| \le W_{\max}$ therefore attains the maximum over the relaxation that drops prefix closure while keeping the budget and per-request bounds.

\emph{Step 2 (Prefix closure).}
For any selected non-root node $v$ in request $b$ with parent $u = \pi(v)$, either $u = r_b$ (always included) or $q_b(v \mid u) \in [0, 1]$ gives $\hat{s}(v) = \hat{s}(u) q_b(v \mid u) \le \hat{s}(u)$ while $d(u) = d(v){-}1 < d(v)$.
Thus $u \succ v$, so $u$ is selected before $v$ (either in request $b$'s reserved floor or in the free pool before cap $W_{\max}$ is reached).
Hence every subtree $S_b^*$ is prefix-closed and optimal for Equation~\eqref{eq:forest_obj}.

\emph{Step 3 (Parallel-wave equivalence).}
Fix the same ancestor-compatible total order $\succ$ in every wave.
Within each request $b$, wave $t$ reserves the highest-ranked discovered non-root nodes up to $m{-}1$ (reserving floor capacity for undiscovered nodes if fewer than $m{-}1$ exist), fills the remaining free pool of capacity $T{-}Bm$ globally in order $\succ$ subject to $|S_b| \le W_{\max}$, and expands each selected, unexpanded node $u$ with $d(u)<\min(d_{\max}, W_{\max}{-}1)$, including requests already at their cap so newly discovered descendants can displace weaker nodes in subsequent waves.
Consider any non-root node $v \in S_b^*$ from the final greedy solution already discovered at wave $t$.
If $v$ belongs to request $b$'s current reservation, it is immediately selected.
Otherwise, hiding undiscovered candidates can only improve $v$'s local rank within request $b$, so $v$ also lies outside request $b$'s final reservation in $\mathcal{T}_b$ and enters $S_b^*$ through the free pool.
For every request $b'$, the number of free slots claimed ahead of $v$ under $\succ$ equals the count of discovered non-root nodes of $b'$ ranked strictly ahead of $v$ minus $(m{-}1)$, clipped to $[0, W_{\max}{-}m]$.
Because restricting to discovered candidates cannot increase that count for any request $b'$, total free slots claimed ahead of $v$ at wave $t$ remain strictly less than $T{-}Bm$, and request $b$'s local rank of $v$ stays at most $W_{\max}{-}1$.
Hence every discovered $v \in S_b^*$ is selected in wave $t$ and expanded whenever it can have a descendant in $S_b^*$.
By induction on depth, every node of $\{S_b^*\}$ is discovered within at most $\min(d_{\max}, W_{\max}{-}1)$ waves, and the final selection pass recovers $\{S_b^*\}$ identically.

\emph{Step 4 (Expected newly emitted tokens).}
Under target-draw acceptance, each active request $b$ produces one first draw conditioned on its pending root (indicator $1$) plus $\sum_{v \in S_b \setminus \{r_b\}} \mathbf{1}[E_v]$, where $E_v$ denotes the joint event that the target matches the path through $v$ and can still continue before end-of-sequence or remaining-length exhaustion.
With greedy decoding, the match is deterministic given the target state and draft probabilities estimate it prior to verification.
If $\hat{s}(v) = \Pr(E_v)$, scores are non-increasing since $E_v \subseteq E_{\pi(v)}$, and linearity of expectation yields $\mathbb{E}[A(S)] = B + \sum_{b=1}^{B} \sum_{v \in S_b \setminus \{r_b\}} \Pr(E_v)$ without assuming independence.
\end{proof}

\subsection{Exchange and Budget Monotonicity}
\label{app:proof_branch}

Freeze all prefixes, candidate supports, and normalized conditional distributions $q_b(\cdot\mid u)$ without renormalizing kept subsets.
Use cap $W_{\max}\ge 2$, floor $m\in\{1,2\}$, and feasible budget $Bm < T \le B W_{\max}$, assuming full-length primary chains ($d_{\max}{+}1 \ge W_{\max}$).
(For $m \ge 3$, an off-chain sibling of the root's top child can enter the reserved floor and displace the second chain token, so Proposition~\ref{prop:branch_criterion} focuses on the practical floors $m \in \{1,2\}$.)
Global Chain retains only each parent's highest-probability child under $\succ$ with unchanged edge probability.
Let $C_b$ be the selected chain for request $b$, with size $n_b$ and tail $t_b$.
Define $\lambda$ as the minimum tail score over requests with $n_b>m$.
Write $\theta_b$ for $\lambda$ if $n_b < W_{\max}$ and $\hat{s}(t_b)$ if $n_b = W_{\max}$.
Let $\beta_b$ be the highest score of any non-primary child along $C_b$ (or zero).

\begin{proof}[Proof of Proposition~\ref{prop:branch_criterion}]
Since $Bm < T \le B W_{\max}$, some chain has a removable tail $v_{\min}$ of score $\lambda$, and any full request has $W_{\max}>m$ slots so its tail is removable with $\hat{s}(t_b) \ge \lambda$.

\emph{Sufficiency.}
Suppose an alternative child $y$ of a selected node $u$ in request $b$ scores $\beta_b>\theta_b$.
Remove $t_b$ if request $b$ is full, or $v_{\min}$ otherwise.
The removed leaf has score $\theta_b$.
It cannot be $u$ because $\hat{s}(u)\ge\hat{s}(y)>\theta_b$.
Adding $y$ preserves prefix closure, size bounds, and total budget while raising the score by $\beta_b-\theta_b$.

\emph{Necessity.}
Suppose $\beta_b\le\theta_b$ for every request, and consider any node outside $C_b$ via the first edge on its path leaving $C_b$.
If that edge takes an alternative child, it and its descendants score at most $\beta_b$.
If it extends the greedy chain on a full request ($n_b{=}W_{\max}$), monotonicity gives score at most $\hat{s}(t_b)$.
If it extends a non-full request ($n_b{<}W_{\max}$), the next chain node $z$ is already eligible in Global Chain's free pool, so $\hat{s}(z) \le \lambda$ (otherwise $z \succ v_{\min}$, contradicting Global Chain's choice of $v_{\min}$).
Take any feasible alternative forest $S'$.
For each full request $b$, every node outside $C_b$ scores at most $\hat{s}(t_b)$.
Replacing $S'_b$ by the prefix of $C_b$ of size $|S'_b|$ preserves feasibility without lowering the score.
Every outside node of a non-full request scores at most $\lambda$.

Replacing each remaining $S'_b$ by its root and $|S'_b|{-}1$ highest-ranked non-root nodes under $\succ$ preserves feasibility without reducing the score.
For $m \in \{1, 2\}$, the shared tie order guarantees that the first $m$ chain nodes $\mathcal{R}_b$ satisfy $\mathcal{R}_b \subseteq S'_b$ on every request.
Setting $U'_b = S'_b \setminus \mathcal{R}_b$, $U_b^C = C_b \setminus \mathcal{R}_b$, $A = \bigsqcup_b (U'_b \setminus U_b^C)$, and $D = \bigsqcup_b (U_b^C \setminus U'_b)$ gives $|A| = |D|$ with every node in $A$ scoring at most $\lambda$ and every node in $D$ scoring at least $\lambda$, ruling out strict score gain.

\emph{Half cutoff.}
Because the two largest sibling probabilities sum to at most one, every non-primary child has path score at most $1/2$.
If $\lambda \ge 1/2$, then $\beta_b \le 1/2 \le \lambda \le \theta_b$ for all $b$.
\end{proof}

\begin{proof}[Proof of Proposition~\ref{prop:gap_monotone}]
For each request $b$, rank the first $W_{\max}$ nodes in the full candidate tree and on its primary chain under $\succ$.
Write $f_{b,j}$ and $c_{b,j}$ for the path scores at rank $j$, counting the root first.
Every chain node is also a candidate with the same score.
Consequently $f_{b,j}\ge c_{b,j}$ at every rank.

Remove the first $m$ ranks of each request from both lists and pool the remaining scores across requests.
Write $f_{(k)}$ and $c_{(k)}$ for the $k$-th largest pooled entries.
For any threshold, at least as many forest entries as chain entries exceed it.
It follows that $f_{(k)}\ge c_{(k)}$.
By Lemma~\ref{lem:topk_forest}, the marginal difference at $T=Bm+k$ is
\[
  \Delta(T)-\Delta(T{-}1)=f_{(k)}-c_{(k)}\ge 0.
\]
This holds for any feasible floor when primary chains reach the cap.
With the two floors in Proposition~\ref{prop:branch_criterion}, the policies start from identical reserved nodes.
Thus $\Delta(Bm)=0$ and a strict gain persists at all larger feasible budgets.
\end{proof}

\begin{corollary}[Effect of the minimum allocation]
\label{cor:floor_monotone}
\normalfont
Under Proposition~\ref{prop:gap_monotone}'s assumptions, suppose every request can receive at least two positions.
For a common feasible budget, raising the floor from the root alone to the root and its first choice cannot increase the absolute score gap.
\begin{equation*}
0\le\Delta_{m=2}(T)\le\Delta_{m=1}(T).
\end{equation*}
\end{corollary}

\begin{proof}
On each request the top two nodes are the root and its highest-ranked child in both lists.
Remove these nodes and pool the rest as in the preceding proof.
Write $f_i$ and $c_i$ for the ordered forest and chain scores in the remaining pools.
The sum $D(k)=\sum_{i=1}^k (f_i-c_i)$ is nondecreasing, and the gap for the higher floor equals $D(T-2B)$.

With only the roots reserved, let Global Chain select $n\le B$ primary first children.
Its other $K=T-B-n$ nodes have the top $K$ pooled chain scores, where $K\ge T-2B$.
In the relaxation that drops prefix closure, keep the same roots and first children, then select the top $K$ nodes from the remaining forest pool.
This respects every cap because each request contributes at most $W_{\max}-2$ nodes to the pool.

Lemma~\ref{lem:topk_forest} shows that the relaxation and the original problem have equal optimal values.
The gap at the lower floor is therefore at least $D(K)$, which is at least $D(T-2B)$.
\end{proof}

\paragraph{Optimal single paths.}
Let $P^*(T)$ denote the maximum total draft score attainable by assigning each request one arbitrary root-to-node path under the same constraints ($m \le |P_b| \le W_{\max}$, $\sum_b |P_b| = T$), allowing both each request's path and its length to vary.
Since primary chains are paths and paths are prefix-closed trees, $F^*_{\rm chain}(T) \le P^*(T) \le F^*_{\rm forest}(T)$.

\emph{Necessity of branching.}
Under the assumptions of Proposition~\ref{prop:branch_criterion}, suppose $0<q(e)<1$ on every candidate edge.
Then the exact same exchange criterion decides whether $F^*_{\rm forest}(T) > P^*(T)$: if a single-path allocation attains $F^*_{\rm forest}(T)$, consider any path's first deviation from the primary chain and replace its terminal node by the omitted primary child at that fork.
This preserves size and prefix closure, while the omitted primary child scores at least as high as the chosen sibling, which strictly outscores any descendant under $0 < q(e) < 1$.
Optimality therefore forces every deviation to be terminal and tied, and resolving all ties yields a primary-chain optimum of the same score.
Equivalently, whenever $\max_b(\beta_b{-}\theta_b) > 0$ in Equation~\eqref{eq:exchange} with strict edge probabilities, every optimal forest must branch on at least one request.

\emph{Absolute-gap monotonicity against arbitrary paths.}
Under the same fixed-candidate assumptions (requiring only $q(e) \in [0,1]$), $F^*_{\rm forest}(T) - P^*(T) \ge F^*_{\rm forest}(T{-}1) - P^*(T{-}1)$ for all adjacent feasible budgets $T{-}1$ and $T$.
Take an optimal single-path allocation at budget $T$ with per-request path lengths $n_b \in [m, W_{\max}]$, and let $a$ be the smallest terminal node score among paths with $n_b > m$.
Removing that terminal node gives a feasible single-path allocation at $T{-}1$, so $P^*(T) - P^*(T{-}1) \le a$.
Meanwhile, every path with $n_b > m$ supplies $n_b$ distinct nodes scoring at least $a$, so ranks $m{+}1$ through $n_b$ in request $b$'s sorted candidate list all score at least $a$ and lie within $W_{\max}$.
Across requests, these ranks contribute $\sum_{b:\,n_b>m}(n_b - m) = T - Bm$ eligible entries scoring at least $a$.
By Lemma~\ref{lem:topk_forest}, the marginal forest gain $F^*_{\rm forest}(T) - F^*_{\rm forest}(T{-}1)$ equals the $(T{-}Bm)$-th highest eligible entry across requests, hence is at least $a$.
Combining both bounds gives $F^*_{\rm forest}(T) - P^*(T) \ge F^*_{\rm forest}(T{-}1) - P^*(T{-}1)$.

\emph{Size of the gap.}
The equivalence can fail at unit edge probability.
A positive $\beta_b-\theta_b$ bounds the gain over primary chains from below, but the gain over $P^*$ may be smaller.
For a single request with $m{=}1$, $T{=}W_{\max}{=}3$, root children $(0.5, 0.5)$ breaking ties left, left continuation $0.6$, and right continuation $0.99$, scores are $F^*_{\rm chain}{=}1.8$, $P^*{=}1.995$, and $F^*_{\rm forest}{=}2.0$, so $\beta_1{-}\theta_1{=}0.2$ exceeds $F^*_{\rm forest}{-}P^*{=}0.005$, and raising $0.99$ to $1$ yields $P^*{=}F^*_{\rm forest}{=}2.0$.

\paragraph{Absolute and relative gains.}
Consider a single request with only its root reserved and a cap of four.
The root has probabilities $(0.6,0.4)$.
Each child splits its probability equally, and the main path then continues deterministically.

The primary (and best) chain scores are $1.9$ and $2.2$ at budgets of three and four, respectively.
In each case the forest improves the score by $0.1$.
The relative gain therefore falls from $5.26\%$ to $4.55\%$ even though the absolute gap stays constant.

\subsection{Equivalence to Sequential Decoding}
\label{app:proof_tvd}

\begin{proof}[Proof of Theorem~\ref{thm:tvd0}]
\emph{Step 1 (Inductive invariant).}
After prefill, every active request $b$ holds prompt per-pass KV caches $K_{b,\ell,r}[0\dots L_b{-}1]$ and $V_{b,\ell,r}[0\dots L_b{-}1]$ (layer $\ell$, core pass $r$), per-pass ShortConv histories $h_{b,\ell,r}[0\dots L_b{-}1]$ ($L_b\ge 1$), and pending root $r_b$, matching sequential prefill identically.
At any later decoding step, condition on batch history and assume committed per-pass KV and ShortConv states match sequential autoregressive decoding identically for every active request $b$.

\emph{Step 2 (Single-step forward equivalence).}
Verify each node $v \in S_b$ at logical position $L_b{+}d(v)$ pass-synchronously.
In attention layer $(\ell, r)$, the path-only mask grants $v$ visibility solely to committed per-pass entries $[0\dots L_b{-}1]$, ancestors of $v$, and $v$ itself (intersected with any sliding window), using logical position $L_b{+}d(v)$ to match sequential relative distances exactly.
In depthwise ShortConv layer $(\ell, r)$ of width $L_c$, the ancestor lag table $\Lambda(v)$ maps lag offset $j \in \{0,\dots,L_c{-}1\}$ to $\pi^j(v)$ for $j \le d(v)$, committed slot $L_b{+}d(v){-}j$ for $d(v) < j \le L_b{+}d(v)$, and zero padding otherwise, reproducing sequential causal convolution identically.
Token-wise normalizations, projections, deterministic token-wise routing without capacity drops, and expert MLPs operate independently per token, so induction over prelude, $R$ core passes, and coda yields exact sequential target conditionals $p(\cdot \mid x_{<L_b}, \text{path}(v))$ at every node.

\emph{Step 3 (Lossless emission and compaction).}
Assign each request $b$ an independent stream of future target draws coupled in token emission order (deterministic tie-breaking at $\tau{=}0$).
Because the forest depends only on committed batch history, pending roots, remaining length limits, and independent draft randomness, it is conditionally independent of future target draws.
At $\tau{=}0$, argmax follows exact sequential greedy matches and yields a bonus token when the length limit and end condition permit.
At $\tau{>}0$, direct target-draw traversal consumes one draw from each visited node's exact conditional and emits nothing from unvisited nodes, matching sequential output distributions through every request's stopping time ($\mathrm{TVD}{=}0$).
Let $P_b$ be the sequence of visited nodes starting at the pending root in ascending depth order.
For each continuing request, compaction extends the committed per-pass KV and ShortConv histories along $P_b$ into $[L_b, L_b{+}|P_b|)$ (with the next step requiring only the trailing $L_c{-}1$ committed convolution states, zero-padded when necessary), updates the drafter context from accepted readouts, and promotes the bonus root.
Completed requests are released, preserving the invariant.
\end{proof}

\section{From Score to Throughput}
\label{app:score_to_tput}

\subsection{Verification Cost and Expert Counts}
\label{app:cost_invariance}

\begin{table}[t]
\centering
{\footnotesize
\setlength{\tabcolsep}{0pt}
\renewcommand{\arraystretch}{1.00}
\begin{tabular*}{\columnwidth}{@{\extracolsep{\fill}}ccrrrrrr@{}}
\toprule
 & & \multicolumn{2}{c}{Tokens/step} & \multicolumn{2}{c}{ms/step} & \multicolumn{2}{c}{Throughput change (\%)} \\
\cmidrule(lr){3-4}\cmidrule(lr){5-6}\cmidrule(l){7-8}
$w$ & $B$ & Chain & Forest & Chain & Forest & Gain & 95\% CI \\
\midrule
3 & 4 & 10.24 & 10.30 & 13.34 & 13.33 & +0.60 & [+0.19, +1.03] \\
3 & 8 & 20.63 & 20.49 & 16.05 & 16.06 & $-$0.72 & [$-$1.74, +0.18] \\
3 & 16 & 41.39 & 41.35 & 20.33 & 20.35 & $-$0.19 & [$-$0.43, +0.13] \\
3 & 32 & 83.50 & 83.40 & 27.78 & 27.80 & $-$0.19 & [$-$0.60, +0.12] \\
\midrule
6 & 4 & 12.62 & 13.65 & 15.74 & 15.66 & +8.67 & [+5.46, +12.26] \\
6 & 8 & 25.10 & 25.89 & 19.57 & 19.60 & +3.03 & [+1.21, +4.68] \\
6 & 16 & 50.19 & 52.45 & 26.30 & 26.43 & +4.01 & [+1.21, +6.36] \\
6 & 32 & 101.38 & 106.01 & 39.45 & 39.74 & +3.81 & [+3.20, +4.44] \\
\bottomrule
\end{tabular*}
}
\caption{\textbf{At $w{=}6$, Global Forest lifts commits per step at nearly flat step latency.} On held-out $T_{2B}$, it adds 0.79 tokens/step for 24\,$\mu$s extra at $B{=}8$ and 4.63 for 0.29\,ms extra at $B{=}32$ (exact $6^6{=}46{,}656$ CIs).}
\label{tab:bridge}
\end{table}

\begin{table*}[t]
\centering
{\footnotesize
\renewcommand{\arraystretch}{0.91}
\setlength{\tabcolsep}{0pt}
\begin{tabular*}{\textwidth}{@{\extracolsep{\fill}}cccrrrrrrrr@{}}
\toprule
\multicolumn{11}{c}{\textbf{(a)}~\textit{Per-Step Stage Timing in ms and Active Experts on Four-Pass TML-varloop}} \\
\midrule
 & & & \multicolumn{2}{c}{Draft (ms)} & \multicolumn{3}{c}{Verify (ms)} & \multicolumn{2}{c}{Commit (ms)} & Active experts \\
\cmidrule(lr){4-5} \cmidrule(lr){6-8} \cmidrule(lr){9-10}
$B$ & $w$ & $T$ & Chain & Forest & Chain & Forest & Policy spread & Chain & Forest & Chain / Forest \\
\midrule
4 & 3 & 12 & 1.29 & 1.31 & 12.46 & 12.47 & 0.34\% & 0.26 & 0.27 & 40.9 / 40.7 \\
4 & 4 & 16 & 1.29 & 1.31 & 13.39 & 13.34 & 0.93\% & 0.26 & 0.28 & 48.7 / 47.3 \\
4 & 6 & 24 & 1.30 & 1.31 & 14.87 & 14.77 & 0.87\% & 0.28 & 0.32 & 58.4 / 56.9 \\
\addlinespace[1.5pt]
8 & 3 & 24 & 1.45 & 1.46 & 15.06 & 15.05 & 0.76\% & 0.27 & 0.28 & 57.5 / 57.5 \\
8 & 4 & 32 & 1.45 & 1.47 & 16.40 & 16.36 & 1.19\% & 0.29 & 0.31 & 65.2 / 63.5 \\
8 & 6 & 48 & 1.46 & 1.47 & 18.72 & 18.59 & 0.88\% & 0.29 & 0.39 & 76.0 / 75.0 \\
\addlinespace[1.5pt]
16 & 3 & 48 & 1.90 & 1.91 & 18.99 & 18.99 & 1.22\% & 0.31 & 0.31 & 71.5 / 71.5 \\
16 & 4 & 64 & 1.90 & 1.91 & 20.93 & 20.92 & 1.04\% & 0.32 & 0.35 & 79.9 / 79.8 \\
16 & 6 & 96 & 1.91 & 1.92 & 25.02 & 24.98 & 0.74\% & 0.33 & 0.51 & 90.5 / 89.4 \\
\addlinespace[1.5pt]
32 & 3 & 96 & 2.86 & 2.87 & 25.65 & 25.66 & 1.15\% & 0.35 & 0.35 & 85.1 / 85.1 \\
32 & 4 & 128 & 2.87 & 2.88 & 29.43 & 29.40 & 0.94\% & 0.38 & 0.44 & 93.6 / 93.4 \\
32 & 6 & 192 & 2.88 & 2.89 & 37.40 & 37.39 & 0.43\% & 0.41 & 0.72 & 102.1 / 101.5 \\
\bottomrule
\end{tabular*}
\par\medskip
\setlength{\tabcolsep}{11.0pt}
\begin{tabular}{ccrrrr}
\toprule
\multicolumn{6}{c}{\textbf{(b)}~\textit{CUDA Kernel-Level Verification Profile at $B{=}32$ in ms per Step}} \\
\midrule
$T$ & $w$ & Graphed & GPU sum & Marlin MoE (2 kernels) & All other kernels \\
\midrule
32 & 1 & 16.25 & 15.67 & \textbf{7.43} (47.4\%) & 8.24 (52.6\%) \\
96 & 3 & 24.83 & 23.89 & \textbf{14.31} (59.9\%) & 9.58 (40.1\%) \\
128 & 4 & 28.48 & 27.49 & \textbf{17.48} (63.6\%) & 10.01 (36.4\%) \\
\rowcolor{lsTealWash}
192 & 6 & 36.62 & 35.70 & \textbf{24.00} (67.2\%) & 11.70 (32.8\%) \\
\bottomrule
\end{tabular}
}
\caption{\textbf{Verification time stays within 1.22\% across policies at fixed $(B,T)$, while two Marlin MoE kernels dominate $B{=}32$ growth.} (a) Four batches timed in forward and reverse policy order, with active experts counted separately over 16 steps of the first batch (2DSD DFlash-2, $\tau_c{=}1.5$). Global Forest vs.\ Global Chain draft time differs by $\le 0.02$\,ms and commit by $\le 0.31$\,ms. (b) From $T{=}96$ to $192$, two Marlin kernels contribute 9.69 of 11.82\,ms (82.0\%).}
\label{tab:app_breakdown}
\end{table*}

\begin{table*}[t]
\centering
{\footnotesize
\renewcommand{\arraystretch}{0.90}
\setlength{\tabcolsep}{0pt}
\begin{tabular*}{\textwidth}{@{\extracolsep{\fill}}lcrrrrrrrr@{}}
\toprule
\multicolumn{10}{c}{\textbf{(a)}~\textit{Cross-Pass vs.\ Same-Pass Mixing Across 12 Core Layers}} \\
\midrule
 & & \multicolumn{4}{c}{8 positions} & \multicolumn{4}{c}{24 positions} \\
\cmidrule(lr){3-6} \cmidrule(lr){7-10}
Model & $R$ & Same & Mixed & Experts $\Delta$ & Time $\Delta$ & Same & Mixed & Experts $\Delta$ & Time $\Delta$ \\
\midrule
Inkling 2 Mini & 3 & 27.1 & 29.1 & +7.5\% & +0.8\% & 48.0 & 51.6 & +7.6\% & +3.6\% \\
TML-varloop & 2 & 28.5 & 28.9 & +1.4\% & +0.2\% & 52.9 & 54.0 & +2.1\% & +1.2\% \\
TML-varloop & 4 & 29.1 & 29.4 & +0.9\% & +0.1\% & 54.1 & 55.1 & +1.9\% & +1.1\% \\
TML-varloop & 5 & 29.2 & 29.2 & $-$0.1\% & 0.0\% & 54.5 & 55.1 & +1.1\% & +0.3\% \\
\bottomrule
\end{tabular*}
\par\medskip
\begin{tabular*}{\textwidth}{@{\extracolsep{\fill}}lcrrrrrrrr@{}}
\toprule
\multicolumn{10}{c}{\textbf{(b)}~\textit{Pass-Synchronized Routing Concentration and Pairwise Expert Overlap}} \\
\midrule
 & & \multicolumn{4}{c}{Routing concentration} & \multicolumn{4}{c}{Expert overlap (Jaccard)} \\
\cmidrule(lr){3-6} \cmidrule(lr){7-10}
Model and drafter & $R$ & Top 16 & Top 32 & Gini & Spread & Siblings & Parent--child & Within & Across \\
\midrule
TML-varloop, DFlash-2 (2DSD) & 4 & 55.7\% & 75.1\% & 0.66 & 0.52\% & 0.39$^\dagger$ & 0.31 & 0.28 & 0.17 \\
Inkling 2 Mini, MTP & 3 & 55.1\% & 74.2\% & 0.65 & 0.42\% & 0.60 & 0.31 & 0.29 & 0.17 \\
\bottomrule
\end{tabular*}
}
\caption{\textbf{Mixing core passes raises MoE latency by up to 3.6\% in a microbenchmark, while pass-synchronized routing concentrates on top experts.} (a) Same-pass baseline across 12 core layers. (b) Core visits at $B{=}8, T{=}24$ ($\tau_c{=}1$). Within-request pairs share more experts than cross-request pairs (top-8 Jaccard overlap, Spread is policy spread, $^\dagger$from Equal Tree because this Global Forest trace has no sibling pairs).}
\label{tab:app_crosspass}
\end{table*}

Table~\ref{tab:bridge} breaks down commits and step times for the upper panel of Table~\ref{tab:batch}.
For eight requests at 48 slots, Forest adds \nBridgeBEightTokAdd{} commits per step over Global Chain while the extra step time costs the equivalent of only \nBridgeBEightCostTok{} commits at Global Chain's rate.
Table~\ref{tab:app_breakdown} measures individual stages separately at twelve fixed shapes and profiles CUDA kernels at $B{=}32$.
At a fixed shape, verification time stays within \nSOneCVerSpreadMaxTwo{}\% across all four policies, DFlash-2 draft time differs by at most 0.02\,ms between Global Chain and Global Forest, and two Marlin MoE kernels account for \nSOneCMarlinDeltaShare{}\% of the $T{=}96{\to}192$ kernel-time growth at $B{=}32$.

In Table~\ref{tab:app_crosspass}, mixing core passes raises MoE latency by up to \nXpTTwoFourLatMax{}\% in a 12-layer microbenchmark, whereas within-pass routing concentrates strongly on popular experts.
For the uniform reference in Figure~\ref{fig:teaser_law}a, each token draws eight distinct experts independently out of 128.

\subsection{Frozen Prefixes and Live Decoding}
\label{app:replay_robust}

\begin{table*}[t]
\centering
{\footnotesize
\renewcommand{\arraystretch}{0.92}
\setlength{\tabcolsep}{0pt}
\begin{tabular*}{\textwidth}{@{\extracolsep{\fill}}rrrrrrrccrrr@{}}
\toprule
\multicolumn{12}{c}{\textbf{(a)}~\textit{Frozen-Prefix Criterion Replay --- 96 Steps per Setting, 0/1,056 Mismatches}} \\
\midrule
\multicolumn{3}{c}{Setting} & \multicolumn{6}{c}{Cutoffs, counts, and Global Chain cap hits} & \multicolumn{2}{c}{Commit gain (\%)} & Active experts \\
\cmidrule(lr){1-3} \cmidrule(lr){4-9} \cmidrule(lr){10-11}
$B$ & $w$ & $m$ & Mean $\lambda$ & $\lambda{<}0.5$ & Strict & Alt.\ hit & Weak/Cap & Cap \% & Realloc. & Branch & Forest (spread) \\
\midrule
4 & 3 & 1 & 0.647 & 27 & 11 & 4 & 16 / 0 & 2.3\% & +10.16 & +0.29 & 40.7 (1.8\%) \\
4 & 6 & 1 & 0.149 & 89 & 83 & 46 & 6 / 0 & 26.3\% & +5.75 & +4.69 & 56.9 (2.1\%) \\
8 & 3 & 1 & 0.673 & 21 & 6 & 1 & 15 / 0 & 3.8\% & +13.65 & $-$0.10 & 56.8 (1.8\%) \\
8 & 6 & 1 & 0.127 & 91 & 88 & 69 & 2 / 1 & 28.5\% & +6.76 & +4.50 & 74.4 (1.7\%) \\
16 & 3 & 1 & 0.656 & 17 & 3 & 3 & 14 / 0 & 3.9\% & +14.25 & +0.10 & 71.9 (2.1\%) \\
16 & 6 & 1 & 0.109 & 90 & 90 & 85 & 0 / 0 & 31.6\% & +7.84 & +4.16 & 89.7 (1.3\%) \\
32 & 3 & 1 & 0.680 & 8 & 0 & 0 & 8 / 0 & 4.8\% & +14.46 & 0.00 & 84.3 (1.5\%) \\
32 & 6 & 1 & 0.118 & 90 & 89 & 89 & 1 / 0 & 32.1\% & +8.14 & +3.81 & 100.1 (1.1\%) \\
\addlinespace[2pt]
4 & 3 & 2 & 0.722 & 17 & 3 & 1 & 14 / 0 & 0.0\% & +8.10 & +0.10 & 41.4 (0.9\%) \\
16 & 3 & 2 & 0.734 & 7 & 2 & 2 & 5 / 0 & 2.5\% & +10.87 & +0.05 & 72.5 (0.9\%) \\
32 & 3 & 2 & 0.767 & 4 & 2 & 1 & 2 / 0 & 3.4\% & +11.67 & 0.00 & 84.7 (0.6\%) \\
\bottomrule
\end{tabular*}
\par\medskip
\begin{tabular*}{\textwidth}{@{\extracolsep{\fill}}llrrrrr@{}}
\toprule
\multicolumn{7}{c}{\textbf{(b)}~\textit{Same-Prefix Width vs.\ Cap Decoupling at $B{=}8$ --- Matched 75\% Utilization}} \\
\midrule
Prefix trace & Configuration & $w/W_{\max}$ & Global Chain cap hits & Mean $\lambda$ & Strict gains & Mean $\Delta$ \\
\midrule
$w{=}3$ trace & $(w{=}3, W_{\max}{=}8)$ & 37.5\% & 3.8\% & 0.673 & 6/96 & 0.0016 \\
$w{=}3$ trace & $(w{=}3, W_{\max}{=}4)$ & 75.0\% & 42.6\% & 0.507 & 23/96 & 0.0230 \\
$w{=}3$ trace & $(w{=}6, W_{\max}{=}8)$ & 75.0\% & 28.6\% & 0.135 & 89/96 & 0.9010 \\
\addlinespace[2pt]
$w{=}6$ trace & $(w{=}3, W_{\max}{=}8)$ & 37.5\% & 3.8\% & 0.631 & 7/96 & 0.0054 \\
$w{=}6$ trace & $(w{=}3, W_{\max}{=}4)$ & 75.0\% & 44.9\% & 0.475 & 22/96 & 0.0167 \\
$w{=}6$ trace & $(w{=}6, W_{\max}{=}8)$ & 75.0\% & 28.5\% & 0.127 & 88/96 & 0.9301 \\
\bottomrule
\end{tabular*}
}
\caption{\textbf{Fixed-prefix replays match Proposition~\ref{prop:branch_criterion} with zero errors and separate budget widening from cap tightening.} (a) 1,056 frozen steps (0 mismatches, 83 weak, 1 cap-blocked, Softcap $\tau_c{=}1.5$, four-policy active-expert spread). (b) Matching 75\% utilization on the same prefixes via tighter cap vs.\ wider budget.}
\label{tab:app_replay}
\end{table*}

\begin{table*}[t]
\centering
{\footnotesize
\renewcommand{\arraystretch}{0.94}
\setlength{\tabcolsep}{0pt}
\begin{tabular*}{\textwidth}{@{\extracolsep{\fill}}lrrrrrrrrrrr@{}}
\toprule
\textbf{(a)} & \multicolumn{5}{c}{Frozen replay, $w{=}6$} & \multicolumn{4}{c}{Net commits vs.\ Path} & \multicolumn{2}{c}{Gain at $w{=}6$} \\
\cmidrule(lr){2-6} \cmidrule(lr){7-10} \cmidrule(lr){11-12}
$B, m,$ rule & Need & Detour & $\sum(F{-}C)$ & $\sum(F{-}P)$ & Ret. & $w{=}3$ & $4$ & $5$ & $6$ & F vs.\ P (\%) [95\% CI] & Bat. \\
\midrule
\multicolumn{12}{c}{\textit{TML-varloop, four passes, held-out $T_{2B}$}} \\
\midrule
4, 1, U2.5 & 137 & 56 & 71.6 & 66.5 & 92.9\% & $-$5 & 0 & +21 & +64 & \textbf{+3.46} [+2.53, +4.44] & 6/6 \\
\rowcolor{lsTealWash}
8, 1, U2.5 & 140 & 88 & 142.4 & 129.4 & 90.8\% & $-$3 & +24 & +73 & +145 & \textbf{+3.95} [+2.45, +5.02] & 6/6 \\
16, 1, U2.5 & 140 & 115 & 279.6 & 256.2 & 91.6\% & +5 & +13 & +114 & +299 & \textbf{+4.06} [+3.60, +4.46] & 6/6 \\
32, 1, U2.5 & 140 & 135 & 548.6 & 500.2 & 91.2\% & $-$8 & +41 & +246 & +555 & \textbf{+3.71} [+3.36, +4.12] & 6/6 \\
8, 1, SC1.0 & 131 & 48 & 76.2 & 69.2 & 90.8\% & 0 & +10 & +44 & +100 & \textbf{+2.74} [+2.10, +3.47] & 6/6 \\
8, 1, SC1.5 & 138 & 87 & 150.1 & 139.2 & 92.7\% & $-$3 & $-$1 & +33 & +149 & \textbf{+4.04} [+2.91, +4.99] & 6/6 \\
8, 2, U2.5 & 140 & 88 & 136.7 & 124.1 & 90.7\% & +2 & +24 & +87 & +133 & \textbf{+3.59} [+2.73, +4.90] & 6/6 \\
\midrule
\multicolumn{12}{c}{\textit{Inkling 2 Mini, three passes, held-out $T_{2A}$}} \\
\midrule
8, 1, SC1.5 & 132 & 45 & 76.7 & 68.2 & 88.9\% & $-$3 & $-$10 & $-$8 & +33 & +0.65 [$-$0.10, +1.26] & 5/6 \\
\bottomrule
\end{tabular*}
\par\medskip
\begin{tabular*}{\textwidth}{@{\extracolsep{\fill}}lrrrrrr@{}}
\toprule
\textbf{(b)} Setting & Chain & Path & Forest & Path vs.\ Chain (\%) & Forest vs.\ Path (\%) & F vs.\ Path commits (\%) \\
\midrule
$B{=}4,\ w{=}3$ & 768.6 & 765.8 & \textbf{773.1} & $-$0.37 [$-$0.69, $-$0.01] & \textbf{+0.96} [+0.48, +1.38] & +0.34 \\
$B{=}4,\ w{=}4$ & 815.5 & 812.8 & \textbf{841.5} & $-$0.32 [$-$3.34, +2.22] & \textbf{+3.53} [+1.52, +6.05] & +2.74 \\
\rowcolor{lsTealWash}
$B{=}4,\ w{=}5$ (peak) & 842.7 & 823.3 & \textbf{873.5} & $-$2.31 [$-$3.09, $-$1.58] & \textbf{+6.10} [+3.50, +8.65] & +5.11 \\
\rowcolor{lsTealWash}
$B{=}4,\ w{=}6$ & 802.0 & 800.9 & \textbf{871.5} & $-$0.14 [$-$2.80, +3.74] & \textbf{+8.82} [+5.70, +11.75] & +7.49 \\
\midrule
$B{=}8,\ w{=}3$ & \textbf{1,287.5} & 1,271.5 & 1,277.4 & $-$1.24 [$-$1.77, $-$0.74] & \textbf{+0.47} [+0.01, +0.85] & $-$0.20 \\
\rowcolor{lsTealWash}
$B{=}8,\ w{=}4$ (peak) & 1,334.6 & 1,336.2 & \textbf{1,355.5} & +0.12 [$-$1.13, +2.08] & \textbf{+1.45} [+0.06, +2.84] & +0.77 \\
$B{=}8,\ w{=}5$ & 1,316.3 & 1,312.4 & \textbf{1,343.0} & $-$0.30 [$-$1.73, +1.09] & \textbf{+2.33} [+0.58, +3.88] & +1.64 \\
\rowcolor{lsTealWash}
$B{=}8,\ w{=}6$ & 1,279.6 & 1,250.8 & \textbf{1,318.3} & $-$2.25 [$-$3.60, $-$0.60] & \textbf{+5.40} [+3.52, +7.14] & +4.69 \\
\bottomrule
\end{tabular*}
}
\caption{\textbf{Global Forest vs.\ optimal single paths ($P^*$).} (a) Over 144 steps per row ($k_b{=}3$, 0/4,608 mismatches), Need counts steps requiring a branch and Detour those changing paths or lengths. Ret.\ is $\sum(F^*{-}P^*)/\sum(F^*{-}C)$, followed by net commits across $w{\in}\{3,4,5,6\}$, $w{=}6$ gain, and positive batches (shading marks $B{=}8$). (b) Live decode tokens/s on $T_{2B}$ ($R{=}4$, U2.5, four ABBA repeats, FP32 path search), same-width 95\% CIs, shaded peak/$w{=}6$ rows.}
\label{tab:app_pstar}
\end{table*}

\begin{table*}[t]
\centering
{\footnotesize
\renewcommand{\arraystretch}{0.92}
\setlength{\tabcolsep}{0pt}
\begin{tabular*}{\textwidth}{@{\extracolsep{\fill}}lrr@{}}
\toprule
\multicolumn{3}{c}{\textbf{(a)}~\textit{Live Budget-Widening Interactions $w{=}3 \to 6$ in Percentage Points [95\% CI]}} \\
\midrule
Suite & Global Forest vs.\ Global Chain ($\Delta$ pp) & Equal Tree vs.\ Equal Chain ($\Delta$ pp) \\
\midrule
$B{=}4$ ($T_{2B}$, 6$\times$24) & +8.07 [+5.16, +11.29] & +7.12 [+3.00, +11.89] \\
$B{=}8$ ($T_{2B}$, 6$\times$24) & +3.75 [+1.48, +5.61] & +4.88 [+1.84, +8.00] \\
$B{=}16$ ($T_{2B}$, 6$\times$24) & +4.19 [+1.49, +6.57] & +3.85 [+2.94, +4.81] \\
$B{=}32$ ($T_{2B}$, 6$\times$24) & +4.00 [+3.55, +4.46] & +3.33 [+2.43, +4.39] \\
\midrule
$B{=}4$ (16$\times$64, timing pool, SC1.5) & +5.01 [+1.62, +8.46] & +6.56 [+4.28, +8.96] \\
$B{=}8$ (16$\times$64, timing pool, SC1.5) & +2.85 [+1.92, +3.76] & +4.79 [+3.63, +5.97] \\
$B{=}16$ (14$\times$64, timing pool, SC1.5) & +2.34 [+1.29, +3.42] & +4.73 [+3.86, +5.63] \\
$B{=}8$ (6$\times$24, TML-varloop, Inco AI) & +4.17 [+2.90, +5.48] & +0.79 [$-$0.91, +2.80] \\
$B{=}8$ ($T_{2A}$, Inkling 2 Mini, Inco AI) & +1.09 [$-$0.35, +2.48] & +0.68 [$-$1.46, +2.52] \\
\bottomrule
\end{tabular*}
\par\medskip
{\scriptsize
\begin{tabular*}{\textwidth}{@{\extracolsep{\fill}}lrrrrr@{}}
\toprule
\multicolumn{6}{c}{\textbf{(b)}~\textit{Table~\ref{tab:batch} Upper Panel ($T_{2B}$ U2.5 and SC1.0) and 64-Step Intervals in \%}} \\
\midrule
Suite & Realloc.\ $w{=}3$ & Realloc.\ $w{=}6$ & Branch $w{=}3$ & Branch $w{=}6$ & vs.\ Best Ctrl ($w{=}6$) \\
\midrule
$B{=}4$ ($T_{2B}$, U2.5) & +14.33 [+9.55, +18.42] & +5.18 [+4.16, +6.21] & +0.60 [+0.19, +1.03] & +8.67 [+5.46, +12.26] & \textbf{+6.74} [+4.01, +9.82] \\
$B{=}8$ ($T_{2B}$, U2.5) & +15.34 [+11.99, +18.76] & +5.27 [+3.24, +7.38] & $-$0.72 [$-$1.74, +0.18] & +3.03 [+1.21, +4.68] & \textbf{+2.79} [+0.73, +4.32] \\
$B{=}16$ ($T_{2B}$, U2.5) & +15.69 [+13.95, +17.38] & +4.84 [+3.23, +7.57] & $-$0.19 [$-$0.43, +0.13] & +4.01 [+1.21, +6.36] & \textbf{+3.95} [+1.21, +5.23] \\
$B{=}32$ ($T_{2B}$, U2.5) & +15.07 [+14.04, +16.03] & +4.52 [+3.65, +5.57] & $-$0.19 [$-$0.60, +0.12] & +3.81 [+3.20, +4.44] & \textbf{+3.81} [+3.20, +4.44] \\
\midrule
$B{=}4$ ($T_{2B}$, SC1.0) & +15.57 [+12.90, +18.13] & +7.59 [+4.85, +12.01] & $-$0.30 [$-$0.70, +0.02] & +2.62 [+0.44, +4.60] & \textbf{+2.62} [+0.44, +4.56] \\
$B{=}8$ ($T_{2B}$, SC1.0) & +14.90 [+13.09, +16.65] & +3.75 [+2.54, +4.99] & $-$0.11 [$-$0.14, $-$0.08] & +4.15 [+2.26, +6.32] & \textbf{+4.15} [+2.26, +6.32] \\
$B{=}16$ ($T_{2B}$, SC1.0) & +14.25 [+12.96, +15.40] & +5.28 [+4.55, +6.44] & $-$0.03 [$-$0.09, +0.02] & +2.12 [+1.02, +3.30] & \textbf{+2.12} [+1.02, +3.30] \\
$B{=}32$ ($T_{2B}$, SC1.0) & +14.83 [+13.65, +15.92] & +4.69 [+3.46, +5.97] & $-$0.01 [$-$0.04, +0.03] & +2.40 [+0.98, +3.72] & \textbf{+2.40} [+0.98, +3.72] \\
\midrule
$B{=}4$ (16$\times$64, SC1.5) & +13.34 [+11.28, +15.16] & +8.30 [+5.99, +10.75] & $-$0.46 [$-$1.54, +0.69] & +4.56 [+1.43, +8.16] & \textbf{+4.56} [+1.43, +7.12] \\
$B{=}8$ (16$\times$64, SC1.5) & +12.91 [+11.89, +13.99] & +8.22 [+6.67, +10.14] & $-$0.33 [$-$0.94, +0.24] & +2.52 [+1.52, +3.58] & \textbf{+2.52} [+1.52, +3.58] \\
$B{=}16$ (14$\times$64, SC1.5) & +12.52 [+11.51, +13.60] & +9.03 [+7.90, +10.22] & $-$0.35 [$-$0.81, +0.08] & +1.99 [+0.94, +3.12] & \textbf{+1.99} [+0.94, +3.12] \\
\bottomrule
\end{tabular*}
}
}
\caption{\textbf{Widening the budget strengthens branching across suites, and all eleven wide-budget intervals against the fastest control stay strictly positive.} (a) Live $w{=}3{\to}6$ lifts. (b) Held-out $T_{2B}$ (exact $6^6{=}46{,}656$ resamples) and 64-step paired CIs (4,000 resamples). Only the last column re-selects the fastest same-width control inside each resample.}
\label{tab:app_est}
\end{table*}

Table~\ref{tab:app_replay}a compares forests with primary chains on \nDiagAllElevenSteps{} timing-pool steps at Softcap $\tau_c{=}1.5$ (eight $m{=}1$ and three $m{=}2$ settings, 96 steps each).
Proposition~\ref{prop:branch_criterion} identifies all \nDiagAllElevenPosTotal{} strict score gains with zero mismatches: the target commits more tokens on \nDiagAllElevenPosMore{} steps, the same number on \nDiagAllElevenPosEq{}, and fewer on \nDiagAllElevenPosLess{} (net +\nDiagAllElevenPosNet{} tokens, with \nDiagWidePosNet{} at $w{=}6$ and positive totals in all 24 wide-budget replay batches).
Across the four $m{=}1$ batch sizes, at least one request accepts an off-chain branch on 8 of 384 narrow steps versus 289 of 384 wide steps.
Splitting positive draft-score gaps $\Delta(T)$ at $w{=}6$ into thirds within each batch size using cutoffs from the other five batches lifts the fraction of steps with extra commits from \nDiagWideTertLowPct{}\% to \nDiagWideTertMidPct{}\% to \nDiagWideTertHighPct{}\%, with per-request net gains rising across thirds at every batch size.
Table~\ref{tab:app_replay}b holds prefixes fixed at $B{=}8$ to separate utilization from the exchange threshold: at matched 75\% utilization, widening lowers $\lambda$ far further than tightening the cap.

Table~\ref{tab:app_pstar} tests optimal arbitrary single-path allocations $P^*$ against Global Chain ($C$) and Global Forest ($F^*$) on held-out prompts.
Panel~(a) freezes Global Chain prefixes at $w{=}4$, where each request supplies $97{\times}16$ conditional probabilities and retains $k_b{=}3$ children per parent without renormalizing.
For each length, a backward recursion chooses the child maximizing $q(1+V)$, where $q$ is that child's conditional probability and $V$ is the best remaining suffix score given the child, and a second dynamic program assigns lengths across requests.
We compute all three optima in exact rational arithmetic on decimal representations of the FP64 probabilities across eight settings, 144 steps, and four budgets.
Across all \nPstarTotalPairs{} step--budget pairs, the exchange test identifies all and only strict score gains with zero mismatches, and neither absolute score gap decreases with width.
At each width we verify the three allocations separately from the same prefix and count greedy target matches.
Only the width-four Global Chain advances the prefix, and its first batch reproduces the standalone reference output in every setting.

For eight TML-varloop requests with U2.5 and $m{=}1$, the exchange test triggers on \nPstarBEightWThreeNeedSteps{}, \nPstarBEightWFourNeedSteps{}, \nPstarBEightWFiveNeedSteps{}, and \nPstarBEightNeedSteps{} of 144 steps from width three to six.
Across all seven TML-varloop settings in Table~\ref{tab:app_pstar}a, cumulative net commits over $P^*$ increase strictly at every width step from three to six, and the six-slot difference exceeds the three-slot difference in every paired batch.
At $w{=}6$, pooled commit gains over $P^*$ span \nPstarTmlFpMinOne{}--\nPstarTmlFpMaxOne{}\% with all six paired batches positive in every TML-varloop setting, while Inkling 2 Mini peaks at six slots and beats $P^*$ in five of six batches.
Across the four $B{=}8, m{=}1$ settings, expanding only the single-path search from three children ($3^7$ paths) to sixteen ($16^7$ paths) changes the retained draft-score fraction by at most \nPstarKSixteenDriftPp{}\,pp.

Panel~(b) runs FP32 path search in a CUDA graph with host length allocation.
At $w{=}6$ in warmup, Global Path spends \nLiveGpSelExtraMinMs{}--\nLiveGpSelExtraMaxMs{}\,ms/step more than Forest on drafting and selection.
Forest beats Global Path at all four widths.
Re-selecting both widths inside each paired resample gives peak leads of +\nLiveGpBFourOptPctTwo{}\% ($[+\nLiveGpBFourOptCiLo{}, +\nLiveGpBFourOptCiHi{}]$\%) for four requests and +\nLiveGpBEightOptPctTwo{}\% ($[+\nLiveGpBEightOptCiLo{}, +\nLiveGpBEightOptCiHi{}]$\%) for eight.

Table~\ref{tab:app_est} separates the live $w{=}3{\to}6$ branching interaction from same-width intervals across held-out $T_{2B}$ (U2.5 and same-session fixed SC1.0) and 64-step suites, with all eleven wide-budget intervals against the re-selected fastest control strictly positive.
In a post-hoc cross-rule check on the four wide $T_{2B}$ sessions, comparing frozen U2.5 Forest against the fastest of all six controls across U2.5 and SC1.0 (re-selected inside each exact $6^6$ resample) preserves strictly positive gains at every batch size: \nSFourteenSixCtrlBFourTwo{}\% $[\nSFourteenSixCtrlBFourLo{}, \nSFourteenSixCtrlBFourHi{}]$ at $B{=}4$, \nSFourteenSixCtrlBEightTwo{}\% $[\nSFourteenSixCtrlBEightLo{}, \nSFourteenSixCtrlBEightHi{}]$ at $B{=}8$, \nSFourteenSixCtrlBSixteenTwo{}\% $[\nSFourteenSixCtrlBSixteenLo{}, \nSFourteenSixCtrlBSixteenHi{}]$ at $B{=}16$, and \nSFourteenSixCtrlBThirtyTwoTwo{}\% $[\nSFourteenSixCtrlBThirtyTwoLo{}, \nSFourteenSixCtrlBThirtyTwoHi{}]$ at $B{=}32$.
At $B{=}8$ on $D_{\text{cal}}$, Global Chain favors SC1.0, and using each policy's development choice on $T_{2B}$ gives Forest +\nSFourteenDcalChainScOneGainTwo{}\% $[\nSFourteenDcalChainScOneLo{}, \nSFourteenDcalChainScOneHi{}]$ over Global Chain.

\subsection{Width Selection Across Depths}
\label{app:width_law}

\begin{table*}[t]
\centering
{\footnotesize
\renewcommand{\arraystretch}{0.90}
\setlength{\tabcolsep}{3.4pt}
\begin{tabular}{cccrrrrrrrr}
\toprule
\multicolumn{11}{c}{\textbf{(a)}~\textit{Four-Pass TML-varloop on Held-Out $T_{2B}$ --- $B\in\{4,8,16,32\}$, $w\in\{3,4,5,6\}$}} \\
\midrule
 & & & \multicolumn{5}{c}{Decode throughput (tokens/s)} & Realloc. & \multicolumn{2}{c}{Branch (Forest vs.\ Global Chain)} \\
\cmidrule(lr){4-8} \cmidrule(lr){10-11}
$R$ & $B$ & $w$ & AR & Equal Chain & Equal Tree & Global Chain & Global Forest & (\%) & Gain & 95\% CI (\%) \\
\midrule
4 & 4 & 3 & 407.3 & 671.7 & 671.4 & 768.0 & \textbf{772.6} & +14.3\% & +0.60\% & [+0.19, +1.03] \\
4 & 4 & 4 & 407.3 & 723.8 & 748.2 & 814.9 & \textbf{840.9} & +12.6\% & +3.19\% & [+1.66, +4.61] \\
\rowcolor{lsTealWash}
4 & 4 & 5 & 407.3 & 756.2 & 795.2 & 842.3 & \textbf{873.1} & +11.4\% & +3.66\% & [+1.13, +6.07] \\
4 & 4 & 6 & 407.3 & 762.4 & 816.3 & 801.9 & \textbf{871.4} & +5.2\% & +8.67\% & [+5.46, +12.26] \\
\addlinespace[1.5pt]
4 & 8 & 3 & 769.5 & 1,114.5 & 1,121.5 & \textbf{1,285.4} & 1,276.1 & +15.3\% & $-$0.72\% & [$-$1.74, +0.18] \\
\rowcolor{lsTealWash}
4 & 8 & 4 & 769.5 & 1,169.4 & 1,207.0 & 1,333.2 & \textbf{1,355.1} & +14.0\% & +1.64\% & [+0.33, +2.81] \\
4 & 8 & 5 & 769.5 & 1,202.6 & 1,265.7 & 1,318.2 & \textbf{1,344.6} & +9.6\% & +2.00\% & [+0.67, +3.28] \\
4 & 8 & 6 & 769.5 & 1,218.0 & 1,285.1 & 1,282.1 & \textbf{1,321.0} & +5.3\% & +3.03\% & [+1.21, +4.68] \\
\addlinespace[1.5pt]
4 & 16 & 3 & 1,312.9 & 1,760.1 & 1,778.6 & \textbf{2,036.2} & 2,032.4 & +15.7\% & $-$0.19\% & [$-$0.43, +0.13] \\
\rowcolor{lsTealWash}
4 & 16 & 4 & 1,312.9 & 1,846.7 & 1,891.7 & 2,088.3 & \textbf{2,091.5} & +13.1\% & +0.15\% & [$-$1.38, +1.74] \\
4 & 16 & 5 & 1,312.9 & 1,882.5 & 1,933.6 & 2,010.1 & \textbf{2,066.4} & +6.8\% & +2.80\% & [+1.22, +4.62] \\
4 & 16 & 6 & 1,312.9 & 1,820.3 & 1,909.4 & 1,908.3 & \textbf{1,984.8} & +4.8\% & +4.01\% & [+1.21, +6.36] \\
\addlinespace[1.5pt]
\rowcolor{lsTealWash}
4 & 32 & 3 & 2,101.6 & 2,612.4 & 2,626.8 & \textbf{3,006.2} & 3,000.4 & +15.1\% & $-$0.19\% & [$-$0.60, +0.12] \\
4 & 32 & 4 & 2,101.6 & 2,634.1 & 2,692.3 & \textbf{3,001.8} & 2,990.2 & +14.0\% & $-$0.39\% & [$-$1.54, +0.67] \\
4 & 32 & 5 & 2,101.6 & 2,541.6 & 2,607.9 & 2,756.3 & \textbf{2,795.5} & +8.4\% & +1.42\% & [+0.24, +2.70] \\
4 & 32 & 6 & 2,101.6 & 2,458.7 & 2,554.2 & 2,569.9 & \textbf{2,667.7} & +4.5\% & +3.81\% & [+3.20, +4.44] \\
\bottomrule
\end{tabular}
\par\medskip
{\scriptsize
\setlength{\tabcolsep}{0pt}
\begin{tabular*}{\textwidth}{@{\extracolsep{\fill}}ccrrrrrrr@{}}
\toprule
\multicolumn{9}{c}{\textbf{(b)}~\textit{Deeper Cores: Global-Chain Peak Comparison and Same-Width Branching Across $w\in\{3,4,5,6\}$}} \\
\midrule
 & & & & & \multicolumn{4}{c}{Forest vs.\ same-width Global Chain} \\
\cmidrule(lr){6-9}
$R$ & $B$ & Global Chain peak ($w^*$) & Global Forest peak ($w^*$) & Peak $\Delta$ vs.\ Chain [re-sel.\ CI] & $w{=}3$ & $w{=}4$ & $w{=}5$ & $w{=}6$ [95\% CI] \\
\midrule
6 & 8 & 959.5 ($w{=}4$) & \textbf{979.1} ($w{=}5$) & \textbf{+2.05\%} [+0.84, +3.83] & $-$1.24\% & +1.97\% & +3.70\% & \textbf{+4.51\%} [+1.90, +7.10] \\
6 & 16 & \textbf{1,540.2} ($w{=}4$) & 1,534.1 ($w{=}4$) & $-$0.40\% [$-$1.03, +0.27] & $-$0.11\% & $-$0.40\% & +2.95\% & \textbf{+4.44\%} [+3.69, +5.33] \\
8 & 16 & 1,203.2 ($w{=}4$) & \textbf{1,212.4} ($w{=}4$) & +0.76\% [$-$0.06, +1.52] & +0.17\% & +0.76\% & +4.45\% & \textbf{+5.41\%} [+4.35, +6.55] \\
\bottomrule
\end{tabular*}
}
}
\caption{\textbf{Global Forest's peak advantage is clearest at four and eight requests.} Paired $T_{2B}$ sessions (TML-varloop, 2DSD DFlash-2, uncapped $\tau_c{=}2.5$, shading marks forest peaks). (a) At each policy's fastest width ($R{=}4$), Forest vs.\ fastest of three controls is +3.66\%, +1.64\%, +0.15\%, and $-$0.19\%. (b) For deeper cores, we report peak rates and same-width gains. Figure~\ref{fig:width_law}b marks the widths of the peaks and largest gains.}
\label{tab:app_e4_curve}
\end{table*}

Table~\ref{tab:app_e4_curve} reports all seven TML-varloop width sweeps in Figure~\ref{fig:width_law}.
Table~\ref{tab:batch} compares four-pass peak rates by re-selecting each policy's fastest width and the fastest control in every exact $6^6$ resample.
Selecting widths and the fastest control on five batches and evaluating on the sixth yields leave-one-batch-out gains of \nPeakLooBFour{}\% at $B{=}4$ and \nPeakLooBEight{}\% at $B{=}8$, while the $B{=}16$ and $B{=}32$ peak intervals include zero.

We also test whether Global Chain's width transfers to Forest across all eight DFlash-2 four-width sweeps (Tables~\ref{tab:app_e4_curve} and~\ref{tab:app_batch_all}a).
For each held-out batch, we choose widths for Global Chain and Forest on the other five batches and compare Forest at those two widths on the sixth, pooling tokens and decode time across folds within each sweep.
Relative to tuning Forest separately, reusing Global Chain's width changes pooled Forest throughput by \nLooChainWidthMinPct{}\% to \nLooChainWidthMaxPct{}\%.

Table~\ref{tab:app_e4_curve}b compares Forest with Global Chain on deeper cores.
All three settings favor Forest at $w{=}6$ with strictly positive intervals, and the clearest peak-width gain remains at $R{=}6, B{=}8$.
This is also the only one of the eight sweeps where the fastest widths differ: deploying Forest at Global Chain's width ($w{=}4$ instead of $w{=}5$) still retains 99.92\% of peak Forest throughput (a \nSFourteenChainWidthLossPct{}\% difference).

\section{Transfer and Deployment}
\label{app:transfer}

\subsection{Cross-Drafter Batches and Burst Queues}
\label{app:batch_queues}

\begin{table*}[t]
\centering
{\footnotesize
\renewcommand{\arraystretch}{0.88}
\setlength{\tabcolsep}{3.0pt}
\begin{tabular}{lclrrrrrr}
\toprule
\multicolumn{9}{c}{\textbf{(a)}~\textit{Inco AI DFlash-2 Batched Sweeps --- Disjoint $T_{2A}$ (Top) and Timing-Pool Suites (Bottom)}} \\
\midrule
 & & & \multicolumn{4}{c}{Decode throughput (tokens/s)} & \multicolumn{2}{c}{Forest vs.\ Global Chain} \\
\cmidrule(lr){4-7} \cmidrule(lr){8-9}
Model & $R$ & $B, w$ (suite) & Equal Chain & Equal Tree & Global Chain & Global Forest & Gain & 95\% CI (\%) \\
\midrule
Inkling 2 Mini & 3 & 8, 3 ($T_{2A}$, SC 1.5) & 1,607.1 & 1,615.9 & 1,722.8 & \textbf{1,723.5} & +0.04\% & [$-$0.50, +0.68] \\
Inkling 2 Mini & 3 & 8, 4 ($T_{2A}$, SC 1.5) & 1,844.8 & 1,838.3 & \textbf{1,988.8} & 1,983.1 & $-$0.29\% & [$-$1.01, +0.36] \\
\rowcolor{lsTealWash}
Inkling 2 Mini & 3 & 8, 5 ($T_{2A}$, SC 1.5) & 1,982.9 & 1,982.3 & 2,106.6 & \textbf{2,150.4} & \textbf{+2.08\%} & [+0.60, +3.74] \\
\rowcolor{lsTealWash}
Inkling 2 Mini & 3 & 8, 6 ($T_{2A}$, SC 1.5) & 2,054.4 & 2,079.4 & 2,149.7 & \textbf{2,173.9} & +1.13\% & [$-$0.40, +2.91] \\
\addlinespace[1.5pt]
TML-varloop & 4 & 8, 3 (6$\times$24) & 1,145.1 & 1,152.2 & \textbf{1,281.0} & 1,279.8 & $-$0.10\% & [$-$0.11, $-$0.08] \\
\rowcolor{lsTealWash}
TML-varloop & 4 & 8, 6 (6$\times$24) & 1,333.3 & 1,352.2 & 1,350.7 & \textbf{1,405.7} & \textbf{+4.07\%} & [+2.82, +5.38] \\
\addlinespace[1.5pt]
Inkling 2 Mini & 3 & 4, 3 (6$\times$24) & 945.1 & 951.3 & \textbf{1,014.6} & 1,013.0 & $-$0.16\% & [$-$0.28, $-$0.07] \\
Inkling 2 Mini & 3 & 4, 6 (6$\times$24) & 1,209.1 & 1,264.4 & 1,310.6 & \textbf{1,339.5} & +2.20\% & [$-$0.70, +5.77] \\
Inkling 2 Mini & 3 & 8, 3 (6$\times$24) & 1,599.4 & 1,606.0 & \textbf{1,716.7} & 1,714.7 & $-$0.12\% & [$-$0.15, $-$0.09] \\
Inkling 2 Mini & 3 & 8, 6 (6$\times$24) & 1,995.3 & 2,067.0 & 2,155.3 & \textbf{2,188.7} & \textbf{+1.55\%} & [+0.43, +2.73] \\
Inkling 2 Mini & 3 & 16, 3 (6$\times$24) & 2,521.3 & 2,520.0 & \textbf{2,720.6} & 2,719.1 & $-$0.06\% & [$-$0.07, $-$0.05] \\
Inkling 2 Mini & 3 & 16, 6 (6$\times$24) & 2,979.8 & 3,065.5 & \textbf{3,211.2} & 3,209.2 & $-$0.06\% & [$-$1.10, +0.70] \\
\addlinespace[1.5pt]
Inkling 2 Mini & 3 & 8, 3 (16$\times$64) & 1,532.1 & 1,537.5 & \textbf{1,672.4} & 1,669.1 & $-$0.20\% & [$-$0.47, 0.00] \\
Inkling 2 Mini & 3 & 8, 6 (16$\times$64) & 2,003.1 & 2,055.7 & 2,142.4 & \textbf{2,168.4} & +1.22\% & [$-$0.15, +2.54] \\
\bottomrule
\end{tabular}
\par\medskip
{\scriptsize
\setlength{\tabcolsep}{3.6pt}
\begin{tabular}{lclrrrrrr}
\toprule
\multicolumn{9}{c}{\textbf{(b)}~\textit{Iterative MTP at $w{=}6$: Commits vs.\ Step Time on Disjoint $T_{2B}$ (Top) and Timing Pool (Bottom)}} \\
\midrule
 & & & \multicolumn{2}{c}{Decode (tok/s)} & \multicolumn{3}{c}{Global Forest vs.\ Equal Tree} & vs.\ Global Chain \\
\cmidrule(lr){4-5} \cmidrule(lr){6-8}
Model & $R$ & $B$ & Eq.\ Tree & Forest & Commits & Step time & Rate $\Delta$ [95\% CI] & Rate $\Delta$ [95\% CI] \\
\midrule
\rowcolor{lsTealWash}
TML-varloop ($T_{2B}$, SC 1.5) & 4 & 8 & \textbf{1,105.5} & 1,102.1 & +2.34\% & +2.64\% & $-$0.30\% [$-$1.21, +0.43] & \textbf{+5.43\%} [+3.85, +7.37] \\
\rowcolor{lsTealWash}
TML-varloop ($T_{2B}$, SC 1.5) & 4 & 16 & \textbf{1,666.0} & 1,655.0 & +1.88\% & +2.56\% & $-$0.66\% [$-$1.79, +0.44] & \textbf{+4.52\%} [+2.86, +6.14] \\
\midrule
Inkling 2 Mini & 3 & 4 & \textbf{904.1} & 883.2 & +1.40\% & +3.80\% & $-$2.31\% [$-$4.06, $-$0.20] & +0.82\% [$-$0.45, +2.37] \\
Inkling 2 Mini & 3 & 8 & \textbf{1,483.9} & 1,461.0 & +1.88\% & +3.48\% & $-$1.54\% [$-$3.90, +1.16] & +0.88\% [$-$0.95, +2.68] \\
\rowcolor{lsTealWash}
Inkling 2 Mini & 3 & 16 & 2,207.8 & \textbf{2,232.9} & +4.53\% & +3.35\% & +1.14\% [$-$0.48, +2.85] & +1.26\% [$-$0.08, +2.95] \\
\addlinespace[1.5pt]
TML-varloop & 4 & 4 & \textbf{725.5} & 705.4 & +0.34\% & +3.20\% & $-$2.77\% [$-$5.27, $-$0.35] & \textbf{+3.46\%} [+1.77, +5.24] \\
TML-varloop & 4 & 8 & \textbf{1,173.1} & 1,147.2 & +0.89\% & +3.17\% & $-$2.21\% [$-$4.98, +0.40] & \textbf{+3.07\%} [+1.84, +4.53] \\
\rowcolor{lsTealWash}
TML-varloop & 4 & 16 & 1,726.3 & \textbf{1,732.8} & +3.26\% & +2.87\% & +0.37\% [$-$0.38, +1.10] & \textbf{+1.90\%} [+0.79, +3.52] \\
\midrule
Inkling 2 Mini & 3 & \multicolumn{5}{l}{Timing-pool narrow $w{=}3$ ($B{=}4/8/16$)} & $-$2.7\% / 0.0\% / +0.2\% & $-$0.9\% / $-$0.3\% / $-$1.2\% \\
TML-varloop & 4 & \multicolumn{5}{l}{Timing-pool narrow $w{=}3$ ($B{=}4/8/16$)} & $-$0.8\% / +0.8\% / +0.9\% & +0.5\% / $-$1.3\% / $-$0.9\% \\
\bottomrule
\end{tabular}
}
}
\caption{\textbf{Batched allocation across drafters.} (a) Inco AI on disjoint $T_{2A}$ (Softcap $\tau_c{=}1.5$) and timing-pool suites (TML-varloop $\tau_c{=}1.0$, Inkling 2 Mini uncapped $\tau_c{=}2.5$). (b) Iterative MTP (up to $d_{\max}{=}7, W_{\max}{=}8$, $6{\times}24$ steps) on disjoint $T_{2B}$ (Softcap $\tau_c{=}1.5$) and the timing pool ($\tau_c{=}1.0$), separating commits from step time (Equation~\eqref{eq:throughput_law}).}
\label{tab:app_batch_all}
\end{table*}

\begin{table*}[t]
\centering
{\footnotesize
\renewcommand{\arraystretch}{0.90}
\setlength{\tabcolsep}{3.5pt}
\begin{tabular*}{\textwidth}{@{\extracolsep{\fill}}llrrrrrr@{}}
\toprule
\multicolumn{8}{c}{\textbf{(a)}~\textit{TML-varloop (2DSD DFlash-2) on Held-Out $T_{2B}$ (U2.5) --- $T(8){=}24$ vs.\ $48$, 12 Seeds}} \\
\midrule
 & & Rate & TTFT & P95 TPOT & P95 comp. & $w{\ge}6$ & Root \\
Load (mean gap) & Policy & (tok/s) & (s) & (ms) & (s) & (\%) & only (\%) \\
\midrule
Moderate (220\,ms) & Batched AR & 434.7 & 7.06 & 18.66 & 16.41 & -- & -- \\
 & Narrow: Equal Chain & 575.0 & 5.17 & 16.07 & 11.77 & 0.7\% & 0.0\% \\
 & Narrow: Equal Tree & 582.9 & 5.12 & 15.56 & 11.68 & 0.7\% & 0.0\% \\
 & Narrow: Global Chain ($m{=}2$) & 598.9 & 4.88 & 17.40 & 11.23 & 1.1\% & 0.0\% \\
 & Narrow: Global Forest ($m{=}2$) & 603.2 & 4.84 & 17.72 & 11.26 & 0.4\% & 0.0\% \\
 & Wide: Equal Chain & 595.2 & 4.92 & 16.94 & 11.41 & 100.0\% & 0.0\% \\
 & Wide: Equal Tree & 620.0 & 4.79 & 16.60 & 11.01 & 100.0\% & 0.0\% \\
 & Wide: Global Chain ($m{=}2$) & 600.2 & 4.74 & 17.83 & 10.99 & 100.0\% & 0.0\% \\
\rowcolor{lsTealWash}
 & Wide: Global Forest ($m{=}2$) & \textbf{622.2} & \textbf{4.62} & 17.09 & \textbf{10.71} & 100.0\% & 0.0\% \\
\addlinespace[1.5pt]
Heavy (64\,ms) & Batched AR & 436.4 & 7.93 & 18.54 & 18.13 & -- & -- \\
 & Narrow: Equal Chain & 575.3 & 6.07 & 16.10 & 13.50 & 0.7\% & 0.0\% \\
 & Narrow: Equal Tree & 583.8 & 6.02 & 15.53 & 13.39 & 0.6\% & 0.0\% \\
 & Narrow: Global Chain ($m{=}2$) & 598.6 & 5.76 & 17.49 & 12.90 & 1.2\% & 0.0\% \\
 & Narrow: Global Forest ($m{=}2$) & 603.8 & 5.73 & 17.77 & 12.96 & 0.4\% & 0.0\% \\
 & Wide: Equal Chain & 596.3 & 5.81 & 16.85 & 13.11 & 100.0\% & 0.0\% \\
 & Wide: Equal Tree & 621.3 & 5.70 & 16.53 & 12.73 & 100.0\% & 0.0\% \\
 & Wide: Global Chain ($m{=}2$) & 599.8 & 5.62 & 17.79 & 12.66 & 100.0\% & 0.0\% \\
\rowcolor{lsTealWash}
 & Wide: Global Forest ($m{=}2$) & \textbf{621.7} & \textbf{5.51} & 17.10 & \textbf{12.40} & 100.0\% & 0.0\% \\
\bottomrule
\end{tabular*}
\par\medskip
\begin{tabular*}{\textwidth}{@{\extracolsep{\fill}}lrrrrrr@{}}
\toprule
\multicolumn{7}{c}{\textbf{(b)}~\textit{Inkling 2 Mini with Inco AI DFlash-2 on Held-Out $T_{2A}$ (Softcap $\tau_c{=}1.5$) --- 12 Arrival Seeds}} \\
\midrule
 & \multicolumn{3}{c}{Moderate burst (180\,ms gap)} & \multicolumn{3}{c}{Heavy burst (60\,ms gap)} \\
\cmidrule(lr){2-4} \cmidrule(lr){5-7}
Policy & Rate (tok/s) & TTFT (s) & P95 TPOT (ms) & Rate (tok/s) & TTFT (s) & P95 TPOT (ms) \\
\midrule
Batched AR & 585.2 & 5.57 & 13.72 & 588.4 & 6.17 & 13.63 \\
Narrow: Equal Chain & 843.6 & 3.74 & 10.65 & 848.4 & 4.41 & 10.53 \\
Narrow: Equal Tree & 841.6 & 3.68 & 10.74 & 842.9 & 4.35 & 10.75 \\
Narrow: Global Chain ($m{=}2$) & 870.8 & 3.58 & 11.81 & 872.4 & 4.25 & 11.88 \\
Narrow: Global Forest ($m{=}2$) & 871.5 & 3.59 & 11.20 & 871.0 & 4.27 & 11.10 \\
Wide: Equal Chain & 941.2 & 3.16 & 10.35 & 939.6 & 3.84 & 10.43 \\
Wide: Equal Tree & 951.1 & 3.13 & 10.02 & 950.5 & 3.79 & 9.97 \\
Wide: Global Chain ($m{=}2$) & 968.4 & \textbf{3.10} & 10.48 & \textbf{968.3} & \textbf{3.78} & 10.41 \\
\rowcolor{lsTealWash}
Wide: Global Forest ($m{=}2$) & \textbf{969.4} & 3.12 & 10.95 & 966.7 & 3.80 & 11.01 \\
\bottomrule
\end{tabular*}
}
\caption{\textbf{Wide Global Forest leads held-out $T_{2B}$ TML-varloop queues and beats Equal splits on $T_{2A}$ Inkling 2 Mini.} 48 balanced requests in four-request bursts ($B_{\max}{=}8$, 192-token limit, 12 seeds). (a) TML-varloop 2DSD (U2.5): wide Forest beats Chain by 3.6\%--3.7\% (12/12 seeds) with shortest TTFT and P95 completion. (b) Inkling 2 Mini Inco AI (SC1.5): wide Forest beats Equal Tree by 1.7\%--1.9\% and matches Chain within 0.2\%.}
\label{tab:app_async}
\end{table*}

Table~\ref{tab:app_batch_all} separates held-out batches from timing-pool sweeps across drafters.
In panel~(a), Inkling 2 Mini with Inco AI on $T_{2A}$ gives Forest its largest lead over Global Chain at $w{=}5$, while both peak at $w{=}6$ with a zero-spanning interval.
In panel~(b), iterative MTP allows up to $d_{\max}{=}7, W_{\max}{=}8$ for global policies and width $w$ for equal policies.
On held-out $T_{2B}$ at $w{=}6$, MTP Forest beats Global Chain by \nSThirteenMtpBEightWideGfGlOne{}\% ($B{=}8$) and \nSThirteenMtpBSixteenWideGfGlOne{}\% ($B{=}16$), exceeding same-session fixed Softcap $\tau_c{=}1.0$ controls (\nSThirteenMtpBEightScOneGfGlOne{}\% and \nSThirteenMtpBSixteenScOneGfGlOne{}\%).
Relative to Equal Tree at $w{=}6$, deeper expansion increases both commits and step time to leave both rates within one percent, whereas at $w{=}3$ Forest leads Equal Tree by 2.80\% ($B{=}8$) and 3.39\% ($B{=}16$).

Table~\ref{tab:app_async} evaluates dynamic burst arrivals with natural EOS retirement across twelve arrival seeds under each target's $D_{\text{cal}}$-locked rule.
On TML-varloop ($T_{2B}$, panel~a), wide Global Forest beats wide Global Chain in throughput on all twelve seeds at both loads (two-sided $p{=}\nBThreeSignFlipP{}$).
Wide Equal Tree achieves lower P95 time per output token, while Forest delivers the lowest mean time to first token and the shortest P95 completion time.
On Inkling 2 Mini ($T_{2A}$, panel~b), sharing slots accounts for most of the gain over equal splits, and the two wide global policies run within 0.2\% of each other.

\subsection{Depth Transfer, Engines, and Scoring}
\label{app:align}

\begin{table*}[t]
\centering
{\footnotesize
\renewcommand{\arraystretch}{0.96}
\setlength{\tabcolsep}{0pt}
\begin{tabular*}{\textwidth}{@{\extracolsep{\fill}}crrrrrrrrr@{}}
\toprule
 & \multicolumn{3}{c}{2DSD} & \multicolumn{4}{c}{\method{}} & \multicolumn{2}{c}{Softcap vs.\ 2DSD} \\
\cmidrule(lr){2-4} \cmidrule(lr){5-8} \cmidrule(lr){9-10}
$R$ & AR & Rate & vs.\ AR & AR & Uncapped ($\tau_c{=}1.0$) & Softcap ($\tau_c{=}1.5$) & vs.\ AR & Gain & 95\% CI (\%) \\
\midrule
3 & 133.8 & 313.1 & 2.34$\times$ & 146.0 & 336.8 & \textbf{360.2} & \textbf{2.47$\times$} & \textbf{+15.05\%} & [+12.58, +17.66] \\
4 & 105.9 & \textbf{290.2} & \textbf{2.74$\times$} & 113.3 & 272.5 & 290.1 & 2.56$\times$ & $-$0.04\% & [$-$1.69, +1.74] \\
5 & 87.8 & 232.7 & \textbf{2.65$\times$} & 92.3 & 226.9 & \textbf{240.7} & 2.61$\times$ & \textbf{+3.43\%} & [+1.62, +5.18] \\
\bottomrule
\end{tabular*}
}
\caption{\textbf{End-to-end throughput of two single-request engines using identical DFlash-2 weights.} Paired on 200 TML-varloop prompts (four ABBA repeats, 1,024-token context, tokens/s). Uncapped runs at $\tau_c{=}1.0$ and Softcap uses Equation~\eqref{eq:softcap_score} at $\tau_c{=}1.5$, with each engine's speedup normalized by its own AR rate.}
\label{tab:2dsd}
\end{table*}

\begin{table*}[t]
\centering
{\footnotesize
\renewcommand{\arraystretch}{0.91}
\setlength{\tabcolsep}{0pt}
\begin{tabular*}{\textwidth}{@{\extracolsep{\fill}}rlrrrrrrr@{}}
\toprule
\multicolumn{9}{c}{\textbf{(a)}~\textit{Paired Depth Transfer on TML-varloop --- Full Rate in tokens/s}} \\
\midrule
 & & & \multicolumn{3}{c}{Chain} & \multicolumn{2}{c}{Tree} & \method{} \\
\cmidrule(lr){4-6} \cmidrule(lr){7-8}
$R$ & Drafter & AR & Frozen & Prop. & Aligned & Softcap (1.0) & \method{} & vs.\ Aligned [95\% CI] \\
\midrule
2 & DFlash-2 (2DSD) & 219.0 & 155.4 & 194.5 & 454.0 & 485.8 & \textbf{492.2} & \textbf{+8.42\%} [+7.34, +9.50] \\
3 & DFlash-2 (2DSD) & 151.8 & 347.3 & -- & 347.3 & 371.9 & \textbf{377.2} & \textbf{+8.61\%} [+7.24, +9.97] \\
4 & DFlash-2 (2DSD) & 112.0 & 232.6 & 203.7 & 269.0 & 287.1 & \textbf{290.4} & \textbf{+7.98\%} [+6.62, +9.29] \\
5 & DFlash-2 (2DSD) & 96.7 & 203.4 & 93.8 & 232.5 & 251.9 & \textbf{256.5} & \textbf{+10.30\%} [+8.97, +11.71] \\
6 & DFlash-2 (2DSD) & 80.3 & 172.9 & 79.7 & 200.1 & 216.2 & \textbf{217.8} & \textbf{+8.87\%} [+7.63, +10.11] \\
7 & DFlash-2 (2DSD) & 70.8 & 152.8 & 98.4 & 175.5 & 187.8 & \textbf{191.4} & \textbf{+9.04\%} [+7.76, +10.33] \\
8 & DFlash-2 (2DSD) & 61.5 & 134.8 & 63.3 & 156.6 & 169.6 & \textbf{171.3} & \textbf{+9.39\%} [+7.94, +10.87] \\
\midrule
2 & MTP & 217.3 & 233.2 & 332.2 & 367.6 & -- & \textbf{398.0} & \textbf{+8.27\%} [+7.00, +9.57] \\
3 & MTP & 146.8 & 270.5 & -- & 270.5 & -- & \textbf{291.9} & \textbf{+7.90\%} [+6.59, +9.26] \\
4 & MTP & 113.8 & 180.5 & 201.1 & 220.9 & -- & \textbf{238.1} & \textbf{+7.80\%} [+6.49, +9.03] \\
5 & MTP & 92.5 & 151.6 & 132.0 & 184.2 & -- & \textbf{199.3} & \textbf{+8.20\%} [+7.13, +9.32] \\
6 & MTP & 78.2 & 130.7 & 97.2 & 157.8 & -- & \textbf{172.3} & \textbf{+9.19\%} [+7.91, +10.51] \\
7 & MTP & 67.7 & 114.9 & 83.6 & 139.4 & -- & \textbf{151.2} & \textbf{+8.49\%} [+7.32, +9.72] \\
8 & MTP & 59.5 & 101.9 & 92.9 & 123.4 & -- & \textbf{134.2} & \textbf{+8.73\%} [+7.45, +10.06] \\
\bottomrule
\end{tabular*}
\par\medskip
\begin{tabular*}{\textwidth}{@{\extracolsep{\fill}}lclrrrrrrr@{}}
\toprule
\multicolumn{10}{c}{\textbf{(b)}~\textit{Cross-Drafter Transfer on Inkling 2 Mini and Seven-Depth TML-varloop in tokens/s}} \\
\midrule
Model & $R$ & Drafter & AR & Frozen & Prop. & Aligned & \method{} & vs.\ Aligned & vs.\ AR \\
\midrule
Inkling 2 Mini & 3 & MTP & 146.4 & 298.5 & -- & 298.5 & \textbf{316.8} & \textbf{+6.1\%} & 2.16$\times$ \\
Inkling 2 Mini & 3 & DFlash-2 (Inco AI) & 153.7 & 436.5 & -- & 436.5 & \textbf{455.6} & \textbf{+4.4\%} & 2.96$\times$ \\
\midrule
TML-varloop & 2 & DFlash-2 (Inco AI) & 215.3 & 292.1 & 406.3 & 486.9 & \textbf{513.3} & \textbf{+5.4\%} & 2.38$\times$ \\
TML-varloop & 3 & DFlash-2 (Inco AI) & 148.9 & 359.4 & -- & 359.4 & \textbf{379.2} & \textbf{+5.5\%} & 2.55$\times$ \\
TML-varloop & 4 & DFlash-2 (Inco AI) & 115.2 & 210.4 & 227.6 & 288.6 & \textbf{307.4} & \textbf{+6.5\%} & 2.67$\times$ \\
TML-varloop & 5 & DFlash-2 (Inco AI) & 95.3 & 180.0 & 142.1 & 249.3 & \textbf{263.7} & \textbf{+5.8\%} & 2.77$\times$ \\
TML-varloop & 6 & DFlash-2 (Inco AI) & 80.3 & 153.2 & 82.4 & 209.6 & \textbf{221.7} & \textbf{+5.8\%} & 2.76$\times$ \\
TML-varloop & 7 & DFlash-2 (Inco AI) & 66.2 & 129.7 & 91.4 & 179.6 & \textbf{189.2} & \textbf{+5.4\%} & 2.86$\times$ \\
TML-varloop & 8 & DFlash-2 (Inco AI) & 61.1 & 119.2 & 79.3 & 164.6 & \textbf{173.6} & \textbf{+5.5\%} & 2.84$\times$ \\
\bottomrule
\end{tabular*}
\par\medskip
\begin{tabular*}{\textwidth}{@{\extracolsep{\fill}}rlrr@{}}
\toprule
\multicolumn{4}{c}{\textbf{(c)}~\textit{Interior-Pass Readout Isolation on TML-varloop --- Relative Gain vs.\ Final-Only Locking}} \\
\midrule
$R$ & Drafter & Aligned (Eq.~\eqref{eq:semantic_remap}) vs.\ Final-only [95\% CI] & Penultimate vs.\ Final-only [95\% CI] \\
\midrule
2 & MTP & $-$0.06\% [$-$1.20, +1.06] & -- \\
4 & MTP & +0.99\% [$-$0.24, +2.20] & -- \\
5 & MTP & $-$0.96\% [$-$1.90, +0.04] & $-$0.26\% [$-$1.36, +0.88] \\
6 & MTP & $-$0.03\% [$-$1.21, +1.19] & +0.55\% [$-$0.47, +1.59] \\
7 & MTP & $-$0.33\% [$-$1.35, +0.73] & $-$0.31\% [$-$1.34, +0.76] \\
8 & MTP & $-$1.81\% [$-$2.93, $-$0.64] & $-$0.57\% [$-$1.55, +0.39] \\
\midrule
2 & DFlash-2 (Inco AI) & +1.07\% [$-$0.31, +2.43] & -- \\
4 & DFlash-2 (Inco AI) & $-$0.55\% [$-$1.79, +0.70] & -- \\
5 & DFlash-2 (Inco AI) & $-$0.08\% [$-$1.31, +1.26] & -- \\
6 & DFlash-2 (Inco AI) & $-$0.61\% [$-$1.82, +0.71] & -- \\
7 & DFlash-2 (Inco AI) & +0.57\% [$-$0.42, +1.69] & -- \\
8 & DFlash-2 (Inco AI) & $-$0.37\% [$-$1.60, +0.91] & -- \\
\bottomrule
\end{tabular*}
}
\caption{\textbf{Stage-locked alignment transfers across 7 depths and 3 drafters, with endpoint locking carrying the gain.} (a) Table~\ref{tab:main} CIs with same-session 2DSD Softcap ($\tau_c{=}1.0$) and \method{} (2DSD uncapped $\tau_c{=}2.5$, MTP Softcap $\tau_c{=}1.0$), positive in all 4 domains. (b) Native Inkling 2 Mini (MTP $\tau_c{=}1.0$, Inco AI Softcap $\tau_c{=}1.5$, with same-session fixed Softcap $\tau_c{=}1.0$ reaching 457.7 tokens/s, +4.9\%, 2.98$\times$ AR) and TML-varloop Inco AI ($\tau_c{=}1.0$). (c) Paired interior-readout diffs vs.\ Final-only locking.}
\label{tab:app_align}
\end{table*}

\begin{table*}[t]
\centering
{\footnotesize
\renewcommand{\arraystretch}{0.91}
\setlength{\tabcolsep}{3.5pt}
\begin{tabular}{llrrrrrrrr}
\toprule
\multicolumn{10}{c}{\textbf{(a)}~\textit{Disjoint Calibration on $D_{\text{cal}}$ --- 48 Prompts, $B{=}8, w{=}6$, Global Forest Decode tokens/s}} \\
\midrule
 & & \multicolumn{5}{c}{Global Forest throughput by $\tau_c$ (tokens/s)} & \multicolumn{3}{c}{Row peak} \\
\cmidrule(lr){3-7} \cmidrule(lr){8-10}
Target--drafter pair & Rule & $1.0$ & $1.5$ & $2.0$ & $2.5$ & $3.0$ & Best $\tau_c$ & vs.\ Chain & Own ECE \\
\midrule
TML-varloop ($R{=}4$, 2DSD) & Softcap & 1,416.1 & 1,446.9 & 1,446.1 & 1,438.7 & 1,399.3 & 1.5 & +5.08\% & 0.039 \\
\rowcolor{lsTealWash}
 & Uncapped & 1,397.7 & 1,428.8 & 1,427.6 & \textbf{1,461.2} & 1,454.0 & 2.5 & \textbf{+4.96\%} & \textbf{0.030} \\
\addlinespace[1.5pt]
\rowcolor{lsTealWash}
Inkling 2 Mini ($R{=}3$, Inco AI) & Softcap & 2,282.3 & \textbf{2,295.2} & 2,240.9 & 2,154.1 & 2,089.2 & 1.5 & \textbf{$-$0.13\%} & \textbf{0.080} \\
 & Uncapped & 2,251.0 & 2,280.5 & 2,278.4 & 2,264.3 & 2,294.6 & 3.0 & $-$0.28\% & 0.040 \\
\addlinespace[1.5pt]
\rowcolor{lsTealWash}
TML-varloop ($R{=}4$, MTP) & Softcap & 1,147.2 & \textbf{1,164.8} & 1,121.5 & 1,019.9 & 966.1 & 1.5 & \textbf{+4.00\%} & \textbf{0.039} \\
 & Uncapped & 1,130.7 & 1,150.5 & 1,145.9 & 1,088.7 & 1,009.6 & 1.5 & +2.35\% & 0.074 \\
\bottomrule
\end{tabular}
\par\medskip
\setlength{\tabcolsep}{6.9pt}
\begin{tabular}{clrrrrrrrr}
\toprule
\multicolumn{10}{c}{\textbf{(b)}~\textit{Single-Request Score-Temperature Sweep Across Depths on 200 TML-varloop Prompts (2DSD DFlash-2)}} \\
\midrule
 & & \multicolumn{5}{c}{End-to-end throughput by $\tau_c$ (tokens/s)} & \multicolumn{3}{c}{Peak and fixed-support ECE} \\
\cmidrule(lr){3-7} \cmidrule(lr){8-10}
$R$ & Rule & $1.0$ & $1.5$ & $2.0$ & $2.5$ & $3.0$ & Best $\tau_c$ & ECE at best & Min.\ ECE ($\tau_c$) \\
\midrule
3 & Uncapped & 345.5 & 353.7 & 362.6 & 364.3 & 367.4 & 3.0 & 0.078 & \textbf{0.022} (2.5) \\
\rowcolor{lsTealWash}
3 & Softcap & 362.2 & \textbf{369.9} & 368.8 & 363.7 & 354.5 & 1.5 & 0.038 & 0.038 (1.5) \\
\addlinespace[2pt]
4 & Uncapped & 279.0 & 286.2 & 291.4 & 295.7 & 297.0 & 3.0 & 0.067 & \textbf{0.021} (2.5) \\
\rowcolor{lsTealWash}
4 & Softcap & 292.2 & \textbf{297.1} & 297.1 & 291.8 & 286.9 & 1.5 & 0.046 & 0.044 (2.0) \\
\addlinespace[2pt]
5 & Uncapped & 237.2 & 245.6 & 246.3 & 249.5 & 248.6 & 2.5 & 0.029 & \textbf{0.029} (2.5) \\
\rowcolor{lsTealWash}
5 & Softcap & 248.4 & \textbf{249.6} & 247.2 & 246.6 & 241.3 & 1.5 & 0.041 & 0.041 (1.5) \\
\bottomrule
\end{tabular}
}
\caption{\textbf{Development throughput selects each pair's scoring rule on the disjoint dev split, with low path-calibration error on TML-varloop.} (a) Fixed 10-rule $D_{\text{cal}}$ selection (0.25\% tie tolerance favoring Softcap): bold/shaded rows mark locked winners (uncapped $\tau_c{=}2.5$ for 2DSD, Softcap $\tau_c{=}1.5$ for Inco AI and MTP). (b) Separate paired single-request sweep on 200 timing prompts (step time varies $<1.6\%$).}
\label{tab:app_calib}
\end{table*}

\begin{table*}[t]
\centering
{\footnotesize
\renewcommand{\arraystretch}{0.98}
\setlength{\tabcolsep}{5.2pt}
\begin{tabular}{lrrrrrrrrr}
\toprule
 & \multicolumn{3}{c}{Full generation} & \multicolumn{2}{c}{$1$--$511$} & \multicolumn{2}{c}{$512$--$1{,}023$} & \multicolumn{2}{c}{$1{,}024$--$2{,}047$} \\
\cmidrule(lr){2-4} \cmidrule(lr){5-6} \cmidrule(lr){7-8} \cmidrule(lr){9-10}
Method & tokens/s & vs.\ AR & Mean tokens & Path & ms/step & Path & ms/step & Path & ms/step \\
\midrule
AR & 114.8 & 1.00$\times$ & 829 & -- & -- & -- & -- & -- & -- \\
MTP & 281.0 & 2.45$\times$ & 848 & 3.58 & 12.55 & 3.73 & 12.74 & 4.07 & 12.92 \\
\rowcolor{lsTealWash}
Softcap DFlash-2 (2DSD) & \textbf{395.6} & \textbf{3.45$\times$} & 868 & 4.70 & 12.10 & 5.26 & 12.23 & 6.10 & 12.36 \\
\bottomrule
\end{tabular}
}
\caption{\textbf{Mean step latency varies by 2--3\% across position ranges up to 2,048 tokens.} Paired four-repeat ABBA evaluation on four-pass TML-varloop ($W{=}8$, $\tau_c{=}1.5$ for DFlash-2, 32 MATH-500 prompts, 2,048-token limit, effort 0.5). Steps are grouped by starting position. Path length is measured before truncation, and rates report full end-to-end throughput against a shared AR baseline.}
\label{tab:app_long_seq}
\end{table*}

Table~\ref{tab:2dsd} compares pass-synchronized \method{} against pipelined 2DSD on 200 prompts with identical DFlash-2 weights, a 1,024-token context, and four ABBA repeats.
Direct end-to-end rates include prefill, and each speedup normalizes by the same engine's AR rate: at four passes the two speculative rates nearly tie, so the lower AR rate gives 2DSD the larger relative speedup.

Table~\ref{tab:app_align}a reports paired intervals for Table~\ref{tab:main} alongside same-session fixed Softcap $\tau_c{=}1.0$ runs.
Across all 56 domain-level comparisons under the Table~\ref{tab:main} rules, the smallest gain over Aligned is \nDomainFortyEightMinOne{}\%.
Panel~(b) reports native Inkling 2 Mini runs and seven-depth Inco AI transfer on TML-varloop.
Panel~(c) isolates mapping interior passes once endpoints are locked: eleven of twelve intervals against final-only locking include zero, while eight-pass MTP trails final-only locking by 1.81\%.

Table~\ref{tab:app_calib}a lists development throughput across all ten rules on $D_{\text{cal}}$ for each of three target--drafter pairs alongside ten-bin own-tree calibration error for the fastest setting in each row.
Across the full sweep, both TML-varloop pairs achieve their lowest error at the selected rule, whereas on Inkling 2 Mini the selected Softcap $\tau_c{=}1.5$ rule has error \nSThirteenDcalInkEce{} against a minimum of 0.034 at uncapped $\tau_c{=}2.5$.

Panel~(b) compares single-request scoring on 200 timing prompts, measuring calibration on a fixed support for the first 32 prompts.
At $\tau_c{=}1$ on four-pass TML-varloop, the softcap reverses \nCrossParentFlipRFour{} of \nCrossParentTotRFour{} cross-depth candidate pairs.
Uncapped $\tau_c{=}3$ and Softcap $\tau_c{=}1.5$ reach nearly identical rates while selecting different trees on 150 of 256 replayed steps, and decode step time varies by less than 1.6\% across all ten rules at each depth.
On 32 MATH-500 prompts with a 2,048-token generation limit, mean step latency varies by 2--3\% across position buckets (Table~\ref{tab:app_long_seq}).

\section{Exactness, Quality, and Sampling}
\label{app:exact}

\paragraph{Path isolation.}
For Figure~\ref{fig:ablations}a, we inspect up to four steps per prompt across four model--drafter setups and sample at most two nodes whose parent is not in the preceding slot from the first qualifying tree (\nSconvTotalNodes{} nodes total).
Ancestor-path ShortConv lifts top-token agreement with sequential decoding from \nSconvPoolFlatMatch{} to \nSconvPoolAncMatch{} and matches every top token on all \nSconvFpCtrlNodes{} separately tested FP32 nodes.
The linear-chain reference compares width-eight paths against sequential AR across \nSconvLinCtrlNodes{} non-root nodes in a separate fixed-prefix test.

\paragraph{FP32 exactness and route pinning.}
Table~\ref{tab:app_exact}a compares five single-request and three batched FP32 modes against sequential decoding (zero mismatches across all \nFpEightEmitted{} tokens), sharing the greedy first token and per-position Gumbel draws for ragged batches at $\tau{=}1$.
Panel~(b) holds inputs, prefixes, and steps fixed within one session and changes only whether routes follow the AR trace.
On Inkling 2 Mini, \nSThirteenFpInkFlips{} of 13,296 layer visits across \nSThirteenFpInkFlipToks{} tokens flip router choices (the first affected token has a $4.5{\times}10^{-8}$ minimum routing margin), and pinning expert routes cuts peak logit discrepancy \nSThirteenFpInkDropX{}$\times$.
Four-pass TML-varloop has zero router flips across 16,500 visits.

\paragraph{Reduced-precision task accuracy.}
Table~\ref{tab:app_accuracy}a separates 14 fixed-rule single-request setups from the two calibrated ones, where fixed Softcap $\tau_c{=}1.0$ trees beat aligned chains by \nQualMatchMinGain{}\%--\nQualMatchMaxGain{}\% on timing prompts and reach \nQualMatchInkSpd{}$\times$ AR on Inkling 2 Mini.
Panel~(b) evaluates 71 batches with batch-clustered paired intervals: batched AR and Global Forest each solve \nBatQualTotGf{} of 564 problems, with a small nonzero macro difference (\nBatQualMacroPp{}\,pp, interval spanning zero) because macro accuracy weights the three domains equally.
Batched AR matches batched \method{} token for token on 91 of 564 prompts and single-request AR on 90.
Excluding the modified HumanEval/32 task leaves the pooled single-request macro difference unchanged to two decimals and shifts the batched difference by 0.0025\,pp.

\paragraph{Positive-temperature sampling.}
Table~\ref{tab:app_stoch}a compares direct target draws with linear rejection and local sampling without replacement on single requests, while panel~(b) holds the direct-draw procedure fixed and varies allocation across eight requests at $w{=}6$.
At both target temperatures, batched direct-draw Forest gains over direct-draw Global Chain, whereas single-request intervals against linear rejection span zero.

\begin{table*}[t]
\centering
{\footnotesize
\renewcommand{\arraystretch}{0.95}
\setlength{\tabcolsep}{3.8pt}
\begin{tabular}{lrrlrrrrrrr}
\toprule
 & & & & & & \multicolumn{2}{c}{Noncontig.\ slots} & Router flips & \multicolumn{2}{c}{Logit error} \\
\cmidrule(lr){7-8} \cmidrule(lr){10-11}
Model & $R$ & $B$ & Mode & Steps & Tokens & All & Accepted & Visits (tok) & Mean & Max \\
\midrule
\multicolumn{11}{c}{\textbf{(a)}~\textit{FP32 Token Agreement Across Eight Decoding Modes}} \\
\midrule
Inkling 2 Mini & 3 & 1 & MTP greedy & 128 & 406 & 620 & 181 & -- & $3.9{\times}10^{-6}$ & $1.0{\times}10^{-4}$ \\
Inkling 2 Mini & 3 & 1 & MTP $\tau{=}1$ & 96 & 286 & 468 & 125 & -- & $3.8{\times}10^{-6}$ & $3.9{\times}10^{-5}$ \\
Inkling 2 Mini & 3 & 1 & Inco AI greedy & 96 & 403 & 429 & 189 & -- & $3.9{\times}10^{-6}$ & $1.8{\times}10^{-4}$ \\
Inkling 2 Mini & 3 & 4 & MTP forest & 24 & 286 & 263 & 146 & -- & $2.6{\times}10^{-3}$ & $6.6{\times}10^{-1}$ \\
TML-varloop & 4 & 1 & 2DSD greedy & 128 & 438 & 531 & 177 & -- & $4.0{\times}10^{-6}$ & $9.7{\times}10^{-5}$ \\
TML-varloop & 4 & 1 & 2DSD $\tau{=}1$ & 96 & 322 & 423 & 136 & -- & $4.0{\times}10^{-6}$ & $1.4{\times}10^{-4}$ \\
TML-varloop & 4 & 4 & 2DSD forest & 24 & 279 & 249 & 133 & -- & $6.1{\times}10^{-6}$ & $6.4{\times}10^{-5}$ \\
\rowcolor{lsTealWash}
TML-varloop & 4 & 4 & 2DSD forest $\tau{=}1$ & 16 & 127 & 110 & 39 & -- & $5.5{\times}10^{-6}$ & $6.5{\times}10^{-5}$ \\
\midrule
\multicolumn{11}{c}{\textbf{(b)}~\textit{Same-Session Matched Route-Pinning Attribution on Four-Request Batched Forests}} \\
\midrule
Inkling 2 Mini & 3 & 4 & MTP unpinned & 24 & 277 & 264 & 141 & 10 (5 tok) & $1.8{\times}10^{-3}$ & $5.8{\times}10^{-1}$ \\
\rowcolor{lsTealWash}
Inkling 2 Mini & 3 & 4 & MTP pinned & 24 & 277 & 264 & 141 & 0 (pinned) & $6.3{\times}10^{-6}$ & $7.4{\times}10^{-5}$ \\
TML-varloop & 4 & 4 & 2DSD unpinned & 24 & 275 & 251 & 128 & 0 (0 tok) & $6.1{\times}10^{-6}$ & $6.3{\times}10^{-5}$ \\
\rowcolor{lsTealWash}
TML-varloop & 4 & 4 & 2DSD pinned & 24 & 275 & 251 & 128 & 0 (pinned) & $6.1{\times}10^{-6}$ & $7.5{\times}10^{-5}$ \\
\bottomrule
\end{tabular}
}
\caption{\textbf{All 2,547 emitted tokens match sequential FP32 decoding with zero mismatches across eight modes.} Verifier runs in FP32 (TF32 off) with BF16 drafters. (b) On identical inputs and prefixes in one session, pinning expert routes cuts Inkling 2 Mini max logit error from 0.576 to $7.4{\times}10^{-5}$ (10 flipped visits across 5 tokens), while TML-varloop has 0 flips.}
\label{tab:app_exact}
\end{table*}

\begin{table*}[t]
\centering
{\footnotesize
\renewcommand{\arraystretch}{0.89}
\setlength{\tabcolsep}{0pt}
\begin{tabular*}{\textwidth}{@{\extracolsep{\fill}}lclrcrcrcrrr@{}}
\toprule
\multicolumn{12}{c}{\textbf{(a)}~\textit{Single-Request Accuracy --- 14 Fixed $\tau_c{=}1.0$ Setups Plus 2 Calibrated Rules}} \\
\midrule
Model & $R$ & Drafter & \multicolumn{2}{c}{GSM8K} & \multicolumn{2}{c}{MATH-500} & \multicolumn{2}{c}{HumanEval+$^*$} & Exact & Macro $\Delta$ & 95\% CI \\
\cmidrule(lr){4-5} \cmidrule(lr){6-7} \cmidrule(lr){8-9}
 &  &  & AR & \method{} & AR & \method{} & AR & \method{} & Seq. & (pp) & (pp) \\
\midrule
Inkling 2 Mini & 3 & MTP & 92.0 & 91.5 & 54.0 & 54.0 & 60.4 & 62.8 & 21.5\% & +0.65 & [$-$1.78, +2.90] \\
TML-varloop & 2 & MTP & 89.0 & 89.0 & 46.5 & 45.5 & 42.7 & 47.0 & 15.6\% & +1.09 & [$-$1.06, +3.24] \\
TML-varloop & 3 & MTP & 89.5 & 91.0 & 49.0 & 49.5 & 54.3 & 53.0 & 19.1\% & +0.26 & [$-$2.07, +2.55] \\
TML-varloop & 4 & MTP & 91.5 & 89.5 & 51.5 & 50.0 & 55.5 & 56.1 & 16.1\% & $-$0.96 & [$-$3.15, +1.22] \\
TML-varloop & 5 & MTP & 92.0 & 90.0 & 51.0 & 51.0 & 56.1 & 54.3 & 14.7\% & $-$1.28 & [$-$3.48, +0.81] \\
\midrule
TML-varloop & 2 & DFlash-2 (2DSD) & 89.0 & 90.5 & 46.5 & 48.5 & 42.7 & 46.3 & 12.9\% & +2.39 & [0.00, +4.68] \\
TML-varloop & 3 & DFlash-2 (2DSD) & 89.5 & 91.5 & 49.0 & 51.0 & 54.3 & 57.9 & 19.7\% & +2.55 & [+0.22, +4.96] \\
TML-varloop & 4 & DFlash-2 (2DSD) & 91.5 & 90.0 & 51.5 & 51.5 & 55.5 & 54.9 & 17.6\% & $-$0.70 & [$-$3.05, +1.61] \\
TML-varloop & 5 & DFlash-2 (2DSD) & 92.0 & 90.5 & 51.0 & 50.5 & 56.1 & 59.1 & 18.1\% & +0.35 & [$-$1.85, +2.61] \\
\midrule
Inkling 2 Mini & 3 & DFlash-2 (Inco AI) & 92.0 & 90.0 & 54.0 & 54.0 & 60.4 & 59.8 & 19.7\% & $-$0.87 & [$-$3.03, +1.15] \\
TML-varloop & 2 & DFlash-2 (Inco AI) & 89.0 & 89.0 & 46.5 & 46.5 & 42.7 & 46.3 & 13.3\% & +1.22 & [$-$1.00, +3.44] \\
TML-varloop & 3 & DFlash-2 (Inco AI) & 89.5 & 90.0 & 49.0 & 49.5 & 54.3 & 57.3 & 18.1\% & +1.35 & [$-$1.18, +3.74] \\
TML-varloop & 4 & DFlash-2 (Inco AI) & 91.5 & 89.5 & 51.5 & 50.5 & 55.5 & 61.0 & 17.4\% & +0.83 & [$-$1.50, +3.25] \\
TML-varloop & 5 & DFlash-2 (Inco AI) & 92.0 & 89.0 & 51.0 & 51.5 & 56.1 & 58.5 & 14.0\% & $-$0.02 & [$-$2.17, +2.14] \\
\midrule
\rowcolor{lsTealWash}
\multicolumn{3}{@{}l}{\textbf{Pooled Softcap 1.0 (7,896 pairs)}} & \multicolumn{6}{c}{\textbf{Micro: 65.45\% vs.\ 65.84\% (+0.39 pp)}} & \textbf{16.98\%} & \textbf{+0.49} & \textbf{[$-$0.37, +1.35]} \\
\midrule
TML-varloop & 4 & 2DSD (U2.5) & 91.5 & 88.5 & 51.5 & 50.5 & 55.5 & 54.9 & 19.3\% & $-$1.54 & [$-$3.85, +0.76] \\
Inkling 2 Mini & 3 & Inco AI (SC1.5) & 92.0 & 91.0 & 54.0 & 53.0 & 60.4 & 59.1 & 20.2\% & $-$1.07 & [$-$3.24, +1.09] \\
\bottomrule
\end{tabular*}
\par\medskip
\setlength{\tabcolsep}{3.7pt}
\begin{tabular}{lrrrrrrr}
\toprule
\multicolumn{8}{c}{\textbf{(b)}~\textit{Batched Accuracy on Four-Pass TML-varloop with 2DSD DFlash-2 --- 71 Batches, Uncapped $\tau_c{=}2.5$}} \\
\midrule
Policy & GSM8K & MATH-500 & HumanEval+$^*$ & Correct & Exact vs.\ AR & Micro $\Delta$ (pp) & Macro $\Delta$ [batch 95\% CI] \\
\midrule
Batched AR & 91.0 & 50.0 & 56.7 & 375/564 & -- & -- & -- \\
Global Chain & 89.0 & 51.5 & 57.9 & 376/564 & 15.8\% & +0.18 & +0.24 [$-$2.66, +2.85] \\
\rowcolor{lsTealWash}
\textbf{Global Forest} & 90.5 & 49.5 & 57.9 & 375/564 & 16.1\% & 0.00 & +0.07 [$-$2.54, +2.64] \\
\bottomrule
\end{tabular}
}
\caption{\textbf{Task accuracy under reduced precision on 564 math and code problems.} (a) 14 single-request setups at $\tau_c{=}1.0$ (512-token limit, effort 0.2, $^*$modified HumanEval/32 root check and 12\,s timeout) plus both calibrated rules below, with the pooled and calibrated-rule macro CIs spanning zero. (b) Global Forest (initial $B{=}8, w{=}6$, Uncapped $\tau_c{=}2.5$, 71 batches) solves 375/564 problems vs.\ 375/564 for AR.}
\label{tab:app_accuracy}
\end{table*}

\begin{table*}[t]
\centering
{\footnotesize
\renewcommand{\arraystretch}{0.94}
\setlength{\tabcolsep}{0pt}
\begin{tabular*}{\textwidth}{@{\extracolsep{\fill}}lcrrrrrrr@{}}
\toprule
\multicolumn{9}{c}{\textbf{(a)}~\textit{Single-Request Post-First Rates in tokens/s and Paired TD Tree Gains [95\% CI]}} \\
\midrule
Setup & $\tau$ & AR & TD chain & Lin.\ rej. & Local WOR & TD tree & vs.\ TD chain & vs.\ Lin.\ rej. \\
\midrule
Inkling 2 Mini ($R{=}3$, MTP) & 0.6 & 138.0 & 225.3 & 229.4 & 193.1 & \textbf{230.4} & \textbf{+2.3\%} [+0.3, +4.3] & +0.4\% [$-$3.2, +4.0] \\
Inkling 2 Mini ($R{=}3$, MTP) & 1.0 & 138.2 & 218.5 & 228.3 & 185.9 & \textbf{235.6} & \textbf{+7.8\%} [+4.1, +11.9] & +3.2\% [$-$1.4, +8.2] \\
TML-varloop ($R{=}4$, 2DSD) & 0.6 & 106.4 & 190.6 & 194.9 & 170.4 & \textbf{198.6} & \textbf{+4.2\%} [+1.9, +6.6] & +1.9\% [$-$1.5, +5.4] \\
TML-varloop ($R{=}4$, 2DSD) & 1.0 & 106.4 & 177.0 & 186.2 & 167.4 & \textbf{189.2} & \textbf{+6.8\%} [+4.1, +9.6] & +1.6\% [$-$2.3, +5.5] \\
\bottomrule
\end{tabular*}
\par\medskip
\setlength{\tabcolsep}{5.5pt}
\begin{tabular}{crrrrrrr}
\toprule
\multicolumn{8}{c}{\textbf{(b)}~\textit{Batched Direct Target-Draw Forests on Four-Pass TML-varloop at $B{=}8, w{=}6$ in Decode tokens/s}} \\
\midrule
$\tau$ & AR & Equal Chain & Equal Tree & Global Chain & Global Forest & vs.\ Global Chain [95\% CI] & vs.\ Equal Chain \\
\midrule
\rowcolor{lsTealWash}
0.6 & 664.5 & 1,264.4 & 1,335.2 & 1,346.4 & \textbf{1,409.4} & \textbf{+4.68\%} [+3.27, +6.17] & \textbf{+11.47\%} \\
\rowcolor{lsTealWash}
1.0 & 694.9 & 1,222.6 & 1,283.1 & 1,267.3 & \textbf{1,328.5} & \textbf{+4.83\%} [+3.59, +6.04] & \textbf{+8.67\%} \\
\bottomrule
\end{tabular}
}
\caption{\textbf{With direct target draws (TD), trees outperform chains at both single-request and batch scale.} (a) Single-request post-first rates on 48 prompts (128-token limit, $W{=}8$, $\tau_c{=}\tau$), where TD trees beat TD chains and local WOR while linear-rejection CIs span zero. (b) Batched $B{=}8, w{=}6$ allocation under direct target draws from a shared greedy first token (16 batches $\times$ 64 steps, TML-varloop, 2DSD DFlash-2, $\tau_c{=}1.5$, decode tokens/s).}
\label{tab:app_stoch}
\end{table*}

\FloatBarrier

\end{document}